\documentclass[10pt,twocolumn,letterpaper]{article}

\usepackage[pagenumbers]{cvpr}
\usepackage{multirow}

\newcommand{\tablegrouprule}{%
    \leaders\hrule height \dimexpr 0.5ex+0.5\cmidrulewidth\relax
                   depth \dimexpr -0.5ex+0.5\cmidrulewidth\relax\hfill}
\newcommand{\tablegroup}[3]{%
    \addlinespace[0.4ex]%
    \multicolumn{#1}{@{}l@{}}{\makebox[0pt][l]{\hbox to #2{%
        \tablegrouprule\hskip 0.8em\relax
        \textcolor[gray]{0.35}{\textbf{\textit{#3}}}%
        \hskip 0.8em\relax\tablegrouprule}}} \\
}

\usepackage{cuted}
\usepackage{array}
\usepackage{colortbl}
\usepackage{algorithm}
\usepackage{algorithmic}
\usepackage{balance}

\makeatletter
\patchcmd{\@maketitle}{\vskip .375in}{\vskip .05in}{}{\PackageError{arxiv-layout}{Title top-spacing patch failed}{Check cvpr.sty}}
\patchcmd{\@maketitle}{\vspace*{24pt}}{\vspace*{6pt}}{}{\PackageError{arxiv-layout}{Title author-spacing patch failed}{Check cvpr.sty}}
\makeatother
\definecolor{cvprblue}{rgb}{0.21,0.49,0.74}
\usepackage[breaklinks,colorlinks,allcolors=cvprblue]{hyperref}

\title{Graph2Act-VLA: Enhancing Long-Horizon Manipulation with Object-Centric Graph Representations of Stage Goals}
\author{Shuai Shao\textsuperscript{1}, Yao Li\textsuperscript{1,2\ensuremath{\dagger}}, Chenxi Li\textsuperscript{1},
Yuxuan Xiao\textsuperscript{3}, WeiKai Shi\textsuperscript{3}, Wuyang Zhang\textsuperscript{1,2,4\ensuremath{\dagger}}\\[3pt]
\normalsize\textsuperscript{1}School of Artificial Intelligence and Data Science, University of Science and Technology of China\\
\normalsize\textsuperscript{2}Suzhou Institute for Advanced Research, University of Science and Technology of China\\
\normalsize\textsuperscript{3}School of Computer Science and Technology, University of Science and Technology of China\\
\normalsize\textsuperscript{4}Suzhou Artificial Intelligence Laboratory\\
\normalsize\textsuperscript{\ensuremath{\dagger}}Corresponding authors}
\hypersetup{pdftitle={\thetitle},pdfauthor={Shuai Shao, Yao Li, Chenxi Li, Yuxuan Xiao, WeiKai Shi, Wuyang Zhang}}

\begin{document}
\maketitle
\begingroup
\frenchspacing
\begin{strip}
    \centering
    \includegraphics[width=\textwidth,trim=0 16bp 0 16bp,clip]{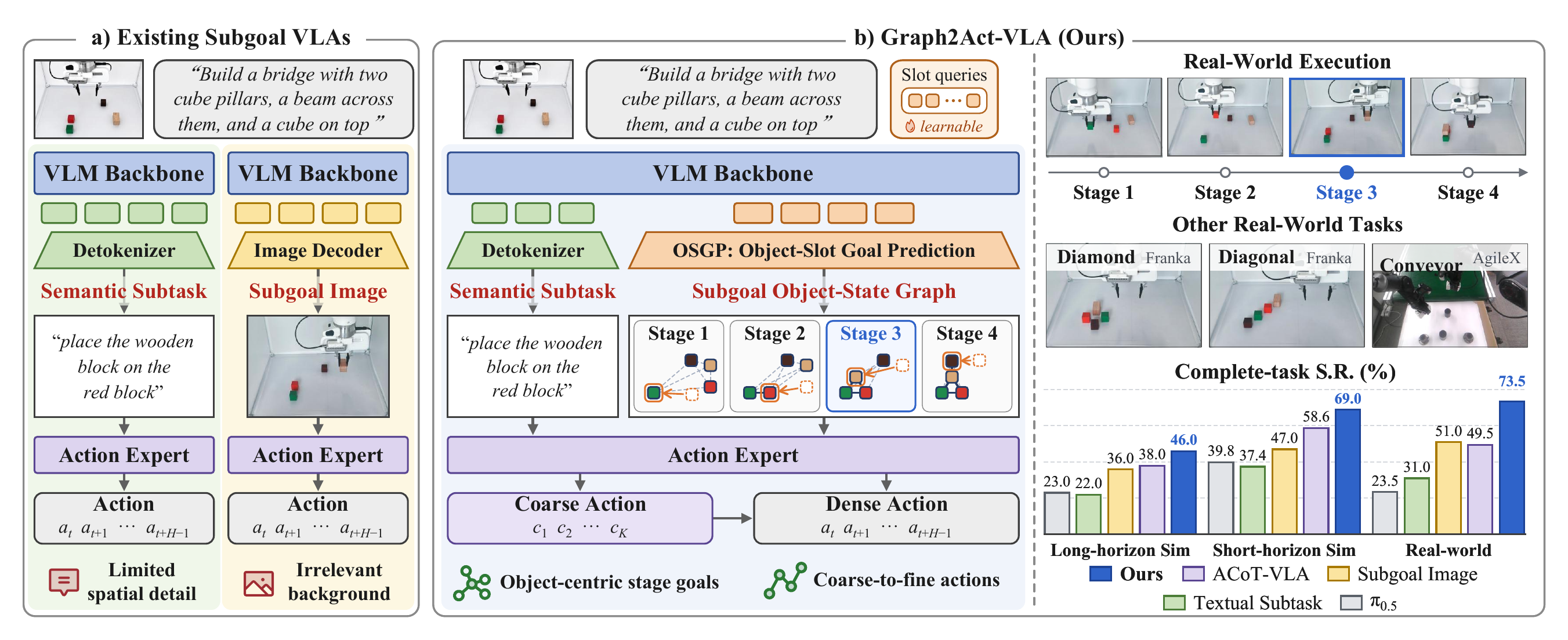}
    \captionsetup{hypcap=false}
    \captionof{figure}{\textbf{Overview.} (a)~Existing VLAs guide long-horizon action generation with semantic subtasks or subgoal images. (b)~Graph2Act-VLA represents stage goals in long-horizon manipulation as Subgoal Object-State Graphs that include the target positions and spatial relations of task-relevant objects. The predicted subgoal graph representations further guide the coarse-to-fine action generation. The examples show a four-stage block-bridge assembly task and other real-world tasks. The results demonstrate improved manipulation success rate in both simulation and the real world for long-horizon manipulation tasks.}
    \label{fig:intro-comparison}
\end{strip}
\endgroup

\begin{abstract}
\begingroup
\frenchspacing
Recent Vision-Language-Action (VLA) models have explored intermediate subgoal representations to guide action generation in long-horizon manipulation. However, existing representations face a fundamental trade-off: semantic subtasks provide concise task descriptions but lack explicit object-state and spatial constraints at the subgoal stage, whereas subgoal images capture complete target object configurations but introduce task-irrelevant background information. To address these limitations, we propose \textbf{Graph2Act-VLA}, a VLA model that learns object-centric stage goals to guide coarse-to-fine action generation. Specifically, we represent each stage goal as a Subgoal Object-State Graph, where nodes encode target object positions and edges capture pairwise spatial relations, providing a compact representation of desired object configurations without reconstructing entire target scenes. An Object-Slot Goal Prediction (OSGP) module encodes these structured goals into intermediate tokens for VLA policy conditioning. To translate object-level goals into actionable motion guidance, a Coarse Motion Guidance (CMG) module in the action expert predicts coarse 3D waypoints towards the stage goal, which guide fine-grained action chunk generation. Extensive experiments across seven simulation tasks and four long-horizon real-world tasks demonstrate that Graph2Act-VLA achieves mean manipulation success rates of 62.4\% and 73.5\%, respectively, outperforming the strongest baselines by 9.7 and 22.5 percentage points. Ablation studies further validate the benefits of structured subgoal representations and coarse-to-fine action generation.

\par
\endgroup

\end{abstract}

\begingroup
\frenchspacing

\section{Introduction}
\label{sec:introduction}

Vision-Language-Action (VLA) models have shown strong capabilities in language-guided robotic manipulation~\cite{kim2024openvla,black2024pi0,liu2025rdt1b,black2025pi05,li2026favla}. However, long-horizon tasks, such as assembly or rearrangement, remain challenging because their stages are interdependent. The object states established in one stage constrain what is feasible in subsequent stages~\cite{lee2021adversarial,mishra2025gfc}. For instance, in block-bridge assembly, the second pillar must be positioned relative to the first so that the two can support the beam. Although only one pillar moves during this stage, the stage goal depends on the configuration of both pillars. This motivates learning stage goals that specify the target positions and spatial relations of task-relevant manipulated objects. 

Many existing approaches guide action generation through intermediate representations, such as semantic subtasks, subgoal images, or structured affordances~\cite{black2025pi05,zhao2025cotvla,li2025coavla}. Despite their benefits, semantic subtasks offer limited spatial detail, while subgoal images include task-irrelevant background (Fig.~\ref{fig:intro-comparison}(a)). For stage-dependent tasks, goal representations should capture dependencies among task-relevant objects: the desired placement of one object depends on the configuration of others. A graph naturally expresses this structure through object states and pairwise relations. We therefore seek to learn relational stage-goal representations from demonstrated stage-end configurations and predict them from current observations and instructions. To use these goals for execution, we further use coarse motion over the remaining stage to guide fine-grained action chunk generation.

To this end, we propose \textbf{Graph2Act-VLA}, a unified VLA model that learns object-centric stage goals to guide coarse-to-fine action generation (Fig.~\ref{fig:intro-comparison}(b)). Graph representations have been used in manipulation for spatial reasoning, goal specification, and planning~\cite{huang2026graphcotvla,zhai2024sgbot,mishra2025gfc}. We represent each stage goal as a Subgoal Object-State Graph, where nodes encode the target positions of task-relevant objects and edges encode their pairwise spatial relations while avoiding the need to reconstruct entire target scenes. To learn these structured goals, we encode annotated stage-end graphs into object-wise representations that combine each object's target position with its spatial relations to other objects. An Object-Slot Goal Prediction (OSGP) module learns to predict these representations from the current input context under object-aligned supervision, encoding the predicted goals into intermediate tokens for VLA models. To translate object-level goals into actionable motion guidance, we introduce a Coarse Motion Guidance (CMG) module in the action expert, which predicts coarse 3D waypoints towards the stage goal. These waypoints provide motion guidance for fine-grained action chunk generation, connecting the stage-level subgoal with low-level action execution.

We evaluate Graph2Act-VLA on seven simulation tasks built on RLBench and VLABench and four real-world tasks on the Franka and AgileX platforms. It achieves mean manipulation success rates of 62.4\% in simulation and 73.5\% in real-world settings, exceeding the strongest baseline in each setting by 9.7 and 22.5 percentage points, respectively.

Our contributions are summarized as follows:
\begin{itemize}
\item We propose \textbf{Graph2Act-VLA}, a unified VLA model that learns object-centric stage goals to guide coarse-to-fine action generation for long-horizon manipulation.

\item We introduce the Subgoal Object-State Graph and Object-Slot Goal Prediction (OSGP) to predict stage goals that encode target positions and pairwise spatial relations of task-relevant objects, including those not manipulated in the current stage.

\item We introduce Coarse Motion Guidance (CMG), where a shared action expert jointly predicts a coarse 3D trajectory for the remainder of the stage and dense action chunks guided by that trajectory.

\item We evaluate Graph2Act-VLA on seven simulation tasks and four real-world tasks on Franka and AgileX, achieving higher mean success rates than the evaluated baselines in both settings.
\end{itemize}
\par
\endgroup

\section{Related Work}
\label{sec:related-work}

\begin{figure*}[t]
\centering
\includegraphics[width=0.95\textwidth]{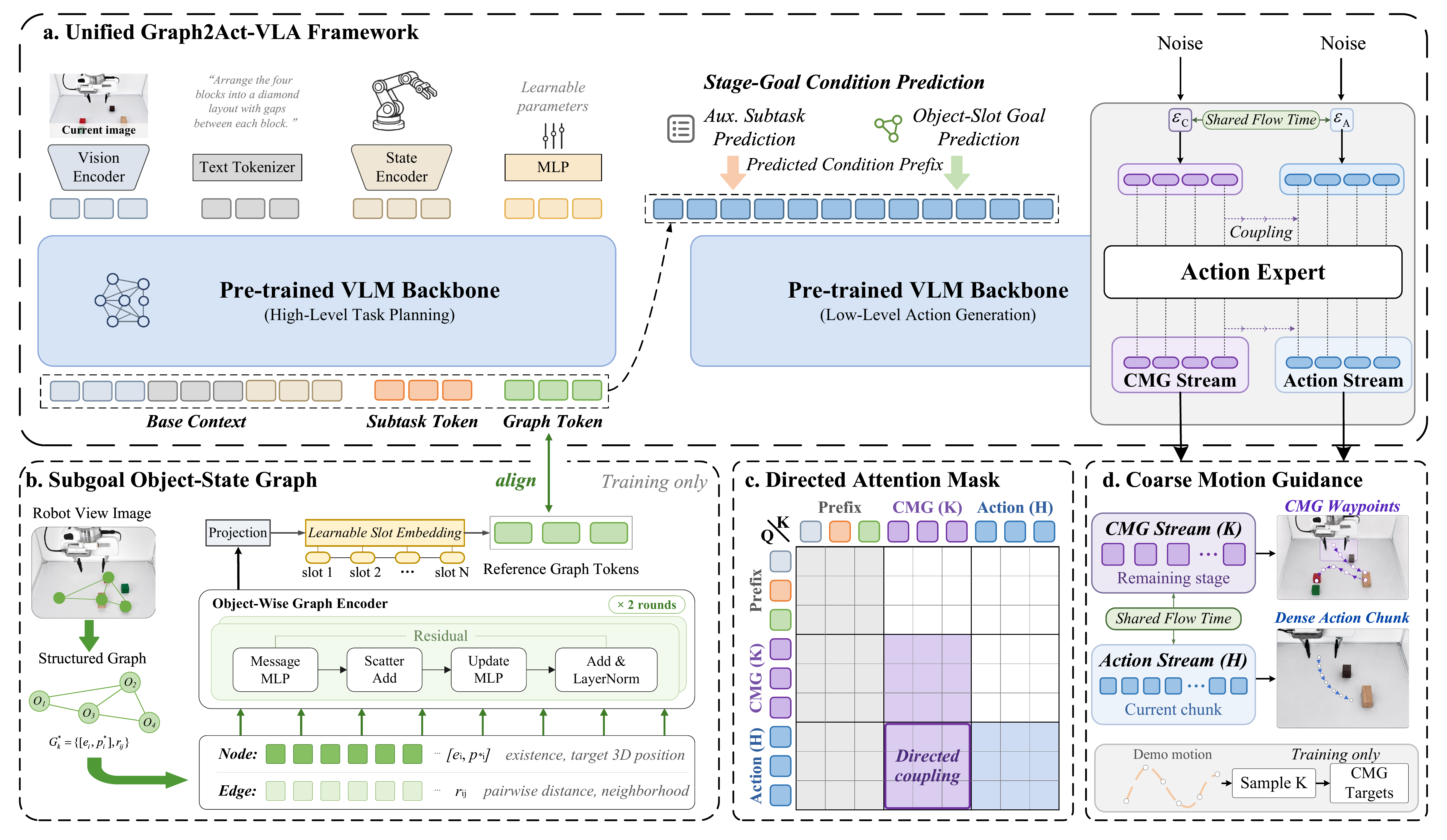}
\caption{\textbf{Framework.} (a)~We propose Graph2Act-VLA, a unified VLA model in which Object-Slot Goal Prediction (OSGP) predicts object-centric graph conditions and an auxiliary branch predicts the semantic subtask. Conditioned on both, a shared Action Expert generates Coarse Motion Guidance (CMG) and dense actions. (b)~A training-only Object-Wise Graph Encoder provides slot-aligned reference graph tokens to supervise OSGP. (c)~Directed guidance--action coupling allows attention only from action states to CMG states. (d)~CMG spans the remainder of the stage with $K$ ordered 3D waypoints, and the action stream generates an $H$-step dense action chunk.}
\label{fig:overview}
\end{figure*}

\noindent\textbf{Long-Horizon Manipulation.}
Intermediate representations connect task instructions to action generation in long-horizon manipulation. One line of research expresses stage intent through skill selection, semantic subtasks, or motion descriptions~\cite{ichter2022saycan,black2025pi05,belkhale2024rth}. Some methods further incorporate reasoning traces, 2D image coordinates, or progress signals~\cite{zawalski2024ecot,chen2026steerable,yang2026hivla,fan2025longvla,yang2025seqvla}. Another line predicts subgoal images, future world states, or visual anticipations interleaved with textual reasoning~\cite{ni2024generate,zhao2025cotvla,zhen20243dvla,zhang2025dreamvla,zhang2026anticipationvla,hu2026bagelvla,gu2025manualvla,qian2026vista,huang2026hwm,liu2026ivlr}. Other approaches provide affordance, motion, or trajectory guidance for action generation~\cite{li2025coavla,li2026tcot,zhong2026acotvla}. Graph2Act-VLA connects predicted object-centric stage goals to dense action chunks through CMG, which spans the remainder of the current stage and is jointly generated with each chunk under directed guidance--action coupling.

\noindent\textbf{Graph Representations for Manipulation.}
Graphs serve different roles in manipulation, including spatial grounding, planning, and goal specification. GraphCoT-VLA encodes observed robot--object configurations in a pose--object graph to support spatial reasoning~\cite{huang2026graphcotvla}, while ProGAL-VLA aligns symbolic subgoals with entities in a 3D graph to condition actions~\cite{darabi2026progalvla}. GraSP-VLA derives symbolic action descriptions from scene graphs to orchestrate VLA skills~\cite{neau2025graspvla}, and GFC composes spatial constraints and skill transitions in a spatiotemporal factor graph for planning~\cite{mishra2025gfc}. SG-Bot uses a goal scene graph to generate a target scene for subsequent matching and rearrangement~\cite{zhai2024sgbot}. Graph2Act-VLA represents stage goals as graphs encoding the target positions and spatial relations of task-relevant objects at stage endpoints, including objects not manipulated in the current stage. Within a unified VLA policy, OSGP predicts these goals as graph tokens from the current policy context under slot-aligned supervision from annotated endpoint graphs.

\section{Method}
\label{sec:method}

Graph2Act-VLA represents the target object configuration of the active stage as a Subgoal Object-State Graph and uses it to guide action generation. Section~\ref{sec:problem-formulation} formulates the problem and outlines the policy. Section~\ref{sec:stage-goal-prediction} presents Object-Slot Goal Prediction (OSGP) for learning object-centric stage goals. Section~\ref{sec:goal-conditioned-generation} describes joint Coarse Motion Guidance (CMG) and action generation, followed by the training objectives in Sec.~\ref{sec:training-objectives}.

\subsection{Problem Formulation and Overview}
\label{sec:problem-formulation}

Long-horizon manipulation is stage dependent because the target object configuration established by each stage constrains subsequent stages.
This configuration is not explicitly specified in the policy inputs.
Graph2Act-VLA therefore predicts stage conditions to guide action generation.
At policy step $t$, the model predicts an $H$-step dense action chunk $A_t=[a_{t+h}]_{h=0}^{H-1}$ from multi-view observations $I_t$, robot state $q_t$, and task instruction $l$.

We train the model by imitation learning on expert demonstrations, each partitioned into ordered stages defined by the task procedure and environment events.
For a training frame $t$ in stage $k$, the annotations comprise a Subgoal Object-State Graph $G_k^*$, an auxiliary semantic subtask $s_k^*$, and a stage endpoint frame $g_k$.
We obtain these annotations with a rule-guided Qwen pipeline (Appendix~\ref{app:automatic-annotation}).
All tasks share a common prompt, with each new task supplying only its ordered manipulation steps and task objects.
Qwen identifies stage boundaries and semantic subtasks from recorded gripper, end-effector, and simulator events, and target 3D positions are read from recorded robot or simulator states, so no manual 3D labeling is required.
These annotations remain fixed within stage $k$, whereas the observations, action targets, and CMG targets vary with $t$.
At deployment, the model predicts stage conditions from $I_t$, $q_t$, and $l$ without stage indices or annotations.

A pre-trained VLM backbone encodes $I_t$, $q_t$, and $l$ into a policy context $H_t$ (Fig.~\ref{fig:overview}).
From $H_t$, OSGP predicts the graph condition $G_t$, while an auxiliary branch predicts the semantic condition $s_t$ in parallel.
The graph condition $G_t$ comprises physical existence logits and object-centric graph tokens, supervised using targets derived from the annotated graph $G_k^*$.
Conditioned on $H_t$ and the stage conditions $z_t=(s_t,G_t)$, a shared Action Expert uses flow matching to synchronously generate CMG waypoints $C_t$ and a dense action chunk $A_t$.
The policy with parameters $\theta$ factorizes as
\begin{equation}
\pi_\theta(A_t,C_t,z_t\,\vert\,H_t)=\pi_\theta(A_t,C_t\,\vert\,H_t,z_t)\,\pi_\theta(z_t\,\vert\,H_t).
\label{eq:factorization}
\end{equation}

\subsection{Subgoal Object-State Graph Prediction}
\label{sec:stage-goal-prediction}

The stage conditions comprise a graph condition $G_t$ and an auxiliary semantic condition $s_t$.
The auxiliary branch maps a pooled summary of $H_t$ to semantic subtask states $T_t^{\mathrm{sub}}$, which form $s_t$ and are decoded into the subtask for the active stage.
For the graph condition, we first define the annotated graph $G_k^*$ in Sec.~\ref{sec:subgoal-graph}, then describe the construction of slot-aligned reference tokens in Sec.~\ref{sec:object-wise-graph-encoder}, and finally present OSGP training and inference in Sec.~\ref{sec:osgp}.

\subsubsection{Subgoal Object-State Graph}
\label{sec:subgoal-graph}

We refer to the task-relevant objects specified by each task as task-defined entities.
For stage $k$, the annotated Subgoal Object-State Graph has $N$ canonical entity slots:
\begin{equation}
\begin{aligned}
G_k^* &= (V_k,R_k),\quad V_k = \left\{v_{k,i}=[e_{k,i},p_{k,i}^*]\right\}_{i=1}^{N},\\
R_k &= \left\{r_{k,ij}=\left[\lVert p_{k,i}^*-p_{k,j}^*\rVert_2,\,n_{k,ij}\right]\right\}_{1\leq i<j\leq N},
\end{aligned}
\label{eq:subgoal-graph}
\end{equation}
where $v_{k,i}$ contains slot $i$'s physical existence indicator $e_{k,i}\in\{0,1\}$ and target 3D reference position $p_{k,i}^*\in\mathbb{R}^3$, taken at the entity centroid or a task-defined keypoint.
The graph is undirected, with each relation $r_{k,ij}$ combining the distance between the two target reference positions and a neighborhood indicator $n_{k,ij}\in\{0,1\}$.

For tasks with at most $N$ entities, the graph specifies the target positions and spatial relations of all task-defined entities at the stage endpoint, including those not manipulated in the active stage.
In this case, each slot retains its entity assignment and target reference convention across the stages of a task.
Across tasks, the same slot may represent different entities, whose identities are determined by the instruction and visual context.
Unused slots are masked when a task contains fewer than $N$ entities.
For tasks exceeding $N$ entities, the graph represents a subset through the slot queue described in Appendix~\ref{app:slot-capacity}.

The indicator $e_{k,i}$ denotes physical existence at the stage endpoint, so occluded, grasped, or contained entities remain existent.
For absent entities, node geometry and incident spatial relations are masked, whereas their canonical slots remain in the graph.
The annotated graph $G_k^*$ provides supervision for predicting the graph condition $G_t$ in Eq.~\eqref{eq:factorization}.

\subsubsection{Object-Wise Graph Encoder}
\label{sec:object-wise-graph-encoder}

Used only during training, the Object-Wise Graph Encoder converts the annotated graph $G_k^*$ into object-wise reference tokens that supervise OSGP predictions in the VLM token space.
Its message passing neural network (MPNN) performs two rounds of relation-aware updates.

We initialize each slot state $h_i^{(0)}$ from $[e_{k,i},p_{k,i}^*]$.
At each round $\ell\in\{1,2\}$, we compute one message for each unordered pair from its two slot states and spatial relation.
The same message is aggregated at both slots.
After two rounds, we project each slot state into the VLM token space and add a Learnable Slot Embedding $E_i^{\mathrm{slot}}$ to encode slot identity:
\begin{equation}
\begin{aligned}
m_{ij}^{(\ell)}&=e_{k,i}e_{k,j}M_\ell\!\left(h_i^{(\ell-1)},h_j^{(\ell-1)},r_{k,ij}\right),\ i<j,\\
\bar{m}_i^{(\ell)}&=\sum_{j<i}m_{ji}^{(\ell)}+\sum_{j>i}m_{ij}^{(\ell)},\\
h_i^{(\ell)}&=e_{k,i}\operatorname{LN}_\ell\!\left(W_\ell^{\mathrm{res}}h_i^{(\ell-1)}+U_\ell\!\left(h_i^{(\ell-1)},\bar{m}_i^{(\ell)}\right)\right),\\
T_{k,i}^{\mathrm{ref}}&=e_{k,i}\left(f_{\mathrm{out}}(h_i^{(2)})+E_i^{\mathrm{slot}}\right),
\end{aligned}
\label{eq:object-wise-graph-encoder}
\end{equation}
where $M_\ell$ and $U_\ell$ are the message and update MLPs, $W_\ell^{\mathrm{res}}$ and $f_{\mathrm{out}}$ are the residual and output projections, and $\operatorname{LN}_\ell$ is LayerNorm.
The existence indicators suppress absent slots and messages involving them.
The second round recomputes messages from slot states that already incorporate relational context from the first round.
The geometric reconstruction objective in Sec.~\ref{sec:osgp} supervises these reference tokens through reconstruction of target positions and pairwise displacements.
The resulting $T_k^{\mathrm{ref}}$ provides one reference token per canonical slot to supervise OSGP.

\subsubsection{OSGP Training and Inference}
\label{sec:osgp}

OSGP predicts object-centric graph tokens from $H_t$ using $N$ learnable slot queries, one for each canonical slot.
The $i$-th slot query is $Q_i^G=f_{\mathrm{in}}(\bar{Q}_i^G)+E_i^{\mathrm{slot}}$, where $\bar{Q}_i^G$ is a learnable embedding and $f_{\mathrm{in}}$ is a learned projection.
The shared Learnable Slot Embedding $E_i^{\mathrm{slot}}$ assigns the same slot identity to queries and reference tokens.

In the shared VLM backbone, slot states initialized from $Q^G=[Q_i^G]_{i=1}^{N}$ attend to the context states and to each other in every layer. Linear heads map the final states $\tilde{H}_t^G$ to object-centric graph tokens and physical existence logits:
\begin{equation}
T_t^G=f_{\mathrm{tok}}\!\left(\tilde{H}_t^G\right),\qquad
\hat{e}_t=f_{\mathrm{e}}\!\left(\tilde{H}_t^G\right).
\label{eq:osgp-prediction}
\end{equation}
The slot queries are independent of the current input, while $T_t^G$ and $\hat{e}_t$ are recomputed from $H_t$ at each policy step.

During training, a slot is valid if $e_{k,i}=1$, and a pair is valid if both slots are valid.
Each predicted token $T_{t,i}^{G}$ of a valid slot is aligned with the corresponding reference token $T_{k,i}^{\mathrm{ref}}$ from Eq.~\eqref{eq:object-wise-graph-encoder}.
A shared geometric decoder reconstructs target positions for valid slots and pairwise displacements for valid pairs from both predicted and reference tokens using the same geometric targets.
The existence logits $\hat{e}_t$ are supervised by $e_{k,i}$ over all canonical slots.
Together, these objectives supervise valid graph tokens to represent the target object positions and spatial relations at stage endpoints.

At deployment, OSGP predicts $T_t^G$ and $\hat{e}_t$ from $H_t$.
These outputs form the graph condition $G_t$ in Eq.~\eqref{eq:factorization}, which is included in the condition prefix in Sec.~\ref{sec:goal-conditioned-generation}.

\subsection{Coarse-to-Fine Action Generation}
\label{sec:goal-conditioned-generation}

The predicted stage conditions specify the semantic intent and target object configuration of the active stage.
To connect these goals to $H$-step action chunks, the shared Action Expert jointly generates each chunk with CMG, a coarse 3D trajectory spanning the remainder of the stage.
Both streams share a condition prefix comprising the policy context, semantic subtask states, and predicted graph tokens, \mbox{$P_t^{\mathrm{cond}}=[H_t;\,T_t^{\mathrm{sub}};\,B(\hat{e}_t)\odot T_t^G]$}, where the hard mask $B(\hat{e}_t)$ suppresses the graph tokens of slots predicted to be physically absent.
Section~\ref{sec:cmg} defines CMG, and Sec.~\ref{sec:joint-generation} describes joint generation with directed coupling.

\subsubsection{Coarse Motion Guidance}
\label{sec:cmg}

CMG represents the remaining motion of the active stage as $K$ temporally ordered waypoint displacements relative to the current end-effector position.

For a training frame $t$ in stage $k$, let $x(u)\in\mathbb{R}^3$ denote the demonstrated end-effector position in the robot base frame at continuous frame coordinate $u$.
We sample $K$ positions at equal temporal intervals from $t$ to the stage endpoint $g_k$ and express them relative to $x(t)$:
\begin{equation}
c_{t,i}^{*}=x\!\left(t+\frac{i}{K}(g_k-t)\right)-x(t),\qquad i=1,\ldots,K,
\label{eq:cmg-target}
\end{equation}
where $x(\cdot)$ is linearly interpolated between adjacent frames and $C_t^{*}=[c_{t,i}^{*}]_{i=1}^{K}$ denotes the clean CMG target.
The last target corresponds to the demonstrated stage endpoint, with $c_{t,K}^{*}=x(g_k)-x(t)$.
At $t=g_k$, all target displacements are zero.
Training targets use the demonstrated future trajectory and $g_k$; deployment requires neither.

For the dual-arm platform, each waypoint concatenates the displacements of the left and right arms, expressed in their respective arm base frames (Appendix~\ref{app:cmg-representation}).

\subsubsection{Synchronous Joint Generation}
\label{sec:joint-generation}

During training, we interpolate the CMG target $C_t^{*}$ and the demonstrated action chunk $A_t^{*}$ with independent standard Gaussian noise samples $\epsilon_C$ and $\epsilon_A$ at a shared flow time $s\in[0,1]$, giving the noisy CMG and action states $\widetilde{C}_t(s)=s\epsilon_C+(1-s)C_t^{*}$ and $\widetilde{A}_t(s)=s\epsilon_A+(1-s)A_t^{*}$.
The shared Action Expert $f_{\mathrm{AE}}$ jointly predicts both velocity fields from the condition prefix, noisy states, and shared flow time under a block-triangular attention mask that implements directed coupling (Fig.~\ref{fig:overview}):
\begin{equation}
\begin{aligned}
\hat{v}_t^{C}&=f_{\mathrm{AE}}^{C}\!\left(P_t^{\mathrm{cond}},\widetilde{C}_t(s),s\right),\\
\hat{v}_t^{A}&=f_{\mathrm{AE}}^{A}\!\left(P_t^{\mathrm{cond}},\widetilde{C}_t(s),\widetilde{A}_t(s),s\right),
\end{aligned}
\label{eq:shared-action-expert}
\end{equation}
where $f_{\mathrm{AE}}^{C}$ and $f_{\mathrm{AE}}^{A}$ are the CMG and action outputs of $f_{\mathrm{AE}}$.
CMG queries attend to the condition prefix and CMG states, whereas action queries additionally attend to action states.
Action generation can thus use the evolving CMG states.

At deployment, both states are initialized with independent Gaussian noise at $s=1$.
At each integration step, the shared Action Expert evaluates both velocity fields from the current states, and both states are updated synchronously.
Integration proceeds to $s=0$ with the condition prefix fixed, producing CMG $C_t$ and the executable action chunk $A_t$.
The robot executes only $A_t$, with CMG serving as guidance during action generation (Algorithm~\ref{alg:deployment-policy-call}).

\subsection{Training Objectives}
\label{sec:training-objectives}

We jointly train the policy with a condition-learning loss $\mathcal{L}_{\mathrm{cond}}$ for stage-condition prediction and a joint flow-matching loss $\mathcal{L}_{\mathrm{gen}}$ for CMG and dense action generation.
The overall objective is
\begin{equation}
\mathcal{L}_{\mathrm{total}}
=
\lambda_1\mathcal{L}_{\mathrm{cond}}
+\lambda_2\mathcal{L}_{\mathrm{gen}},
\label{eq:total-objective}
\end{equation}
where $\lambda_1$ and $\lambda_2$ balance the two loss groups.
The reference graph tokens are first learned by geometric reconstruction and then kept fixed during joint training.
The appendix details the loss terms in Sec.~\ref{app:objective-components} and the training procedure in Sec.~\ref{app:training-setup}.

\begingroup
\frenchspacing
\section{Experiments}
\label{sec:experiments}
\begin{table*}[t]
    \centering
    \caption{Simulation manipulation success rates (\%): 50 trials per RLBench task and 100 per VLABench task ($\dagger$). Intermediate Representation links instructions to actions. Avg.\ is the unweighted task mean per group, or across all seven tasks in the rightmost column. Best results are bold, second-best underlined. $\Delta$ is our gain in percentage points over each column's best baseline.}
    \label{tab:sim-results}
    \begingroup
    \footnotesize
    \setlength{\tabcolsep}{2pt}
    \definecolor{oursband}{RGB}{237,243,251}
    \definecolor{deltaband}{RGB}{248,247,253}
    \definecolor{oursblue}{RGB}{31,78,140}
    \newcommand{\rowband}[1]{%
        \smash{\rlap{\color{#1}%
        \rule[-\dp\strutbox]{\textwidth}{\dimexpr\ht\strutbox+\dp\strutbox\relax}}}}
    \newcommand{\headcell}[1]{\multirow{3}{*}[-0.55ex]{#1}}
    \newcommand{\second}[1]{\underline{#1}}

    \begin{tabular*}{\textwidth}{@{\extracolsep{\fill}}lc*{10}{c}@{}}
        \toprule
        \multicolumn{1}{@{}c}{\headcell{Method}} & \headcell{\shortstack{Intermediate\\Representation}}
        & \multicolumn{3}{c}{\textbf{Long-horizon}} & \multicolumn{6}{c}{\textbf{Short-horizon}}
        & \headcell{\textbf{Avg.}} \\
        \cmidrule(lr){3-5}\cmidrule(lr){6-11}
        & & Color-Consistent & Hidden Block & \multirow{2}{*}{Avg.}
        & Take Frame & Stack & Water & Select & Select & \multirow{2}{*}{Avg.} & \\
        & & Block Stacking & Assembly &
        & Off Hanger & Wine & Plants & Poker$^{\dagger}$ & Fruit$^{\dagger}$ & & \\
        \midrule
        $\pi_{0}$~\cite{black2024pi0} & None & 2.0 & 4.0 & 3.0 & 36.0 & 30.0 & 16.0 & 1.0 & 5.0 & 17.6 & 13.4 \\
        $\pi_{0.5}$~\cite{black2025pi05} & None & 18.0 & 28.0 & 23.0 & 36.0 & 70.0 & 24.0 & 28.0 & 41.0 & 39.8 & 35.0 \\
        Textual Subtask & Language & 20.0 & 24.0 & 22.0 & 36.0 & 66.0 & 24.0 & 26.0 & 35.0 & 37.4 & 33.0 \\
        VLM+$\pi_{0.5}$ & Language & 22.0 & 28.0 & 25.0 & 42.0 & 70.0 & 30.0 & 46.0 & 14.0 & 40.4 & 36.0 \\
        Subgoal Image~\cite{zhao2025cotvla} & Image & \second{32.0} & 40.0 & 36.0 & \second{46.0} & 74.0 & \textbf{38.0} & 54.0 & 23.0 & 47.0 & 43.9 \\
        ACoT-VLA~\cite{zhong2026acotvla} & Action & \second{32.0} & \second{44.0} & \second{38.0} & \second{46.0} & \second{84.0} & 26.0 & \second{76.0} & \second{61.0} & \second{58.6} & \second{52.7} \\
        \midrule
        \rowband{oursband}\textcolor{oursblue}{\textbf{Graph2Act-VLA (Ours)}} & \textbf{Graph}
        & \textbf{40.0} & \textbf{52.0} & \textbf{46.0}
        & \textbf{66.0} & \textbf{88.0} & \second{32.0} & \textbf{81.0} & \textbf{78.0} & \textbf{69.0}
        & \textbf{62.4} \\
        \multicolumn{2}{@{}l}{\rowband{deltaband}$\Delta$ vs.\ best baseline}
        & $+$8.0 & $+$8.0 & $+$8.0 & $+$20.0 & $+$4.0 & $-$6.0 & $+$5.0 & $+$17.0 & $+$10.4 & $+$9.7 \\
        \bottomrule
    \end{tabular*}
    \endgroup
\end{table*}

We evaluate Graph2Act-VLA in simulation and on real-world robotic platforms to address three questions.

\noindent\textit{Q1.}~How effective is Graph2Act-VLA on long-horizon and short-horizon manipulation tasks?

\noindent\textit{Q2.}~How do the individual components and design choices of Graph2Act-VLA contribute to task success?

\noindent\textit{Q3.}~How well does Graph2Act-VLA generalize to unseen object categories, object counts, and stage compositions?

\subsection{Experimental Setup}
\label{sec:experimental-setup}

\noindent\textbf{Datasets and Metrics.}
For simulation, we use only official RLBench~\cite{james2020rlbench} and VLABench~\cite{zhang2025vlabench} assets and demonstrations. Real-world training data comprise 100 teleoperated demonstrations per task on Franka and AgileX (Appendix~\ref{app:data-collection}). We generate stage annotations using a rule-guided Qwen pipeline, as detailed in Appendix~\ref{app:automatic-annotation}. For all tasks, we report manipulation success rate (S.R.), defined as the fraction of trials satisfying all task objectives. For real-world tasks, we also report cumulative stage success rates, defined as the fraction of trials completing the current and all preceding stages.

\noindent\textbf{Compared Baselines.}
Our six baselines cover direct action prediction and intermediate representations in language, visual features, and action space. The $\pi_{0}$~\cite{black2024pi0} and $\pi_{0.5}$~\cite{black2025pi05} baselines directly predict actions from visual observations, robot state, and task instruction. Textual Subtask predicts latent subtask states from the policy context, supervised by stage descriptions, to condition action generation. VLM+$\pi_{0.5}$ uses a separate VLM to predict a description of the current subtask that conditions action generation. Subgoal Image predicts the visual features of a single-view image at the end of the active stage. ACoT-VLA~\cite{zhong2026acotvla} reasons in the action space through coarse action intents. See Appendix~\ref{app:baselines} for implementation details.

\noindent\textbf{Implementation Details.}
We build Graph2Act-VLA on $\pi_{0.5}$, using a PaliGemma 3B VLM backbone and a 300M-parameter Action Expert. Both are initialized from the pretrained $\pi_{0.5}$ checkpoint. Appendix~\ref{app:model-setup} details the training and inference setup.

\subsection{Simulation Experiments}
\label{sec:simulation-experiments}

\noindent\textbf{Long-Horizon Manipulation.}
Using RLBench assets, we construct two long-horizon tasks whose intermediate object configurations support subsequent stages. In \textit{Color-Consistent Block Stacking}, the robot places each large block in its matching color region, then stacks the corresponding small block on top. In \textit{Hidden Block Assembly}, the robot disassembles two stacks, each containing one large and one small block of the same color, and places each block in its matching color region. Each lower block remains hidden until the upper block is removed, and each placement completes one of the four stages. We conduct 50 trials per task.

Across the two tasks, Graph2Act-VLA achieved a mean S.R. of 46.0\%, exceeding $\pi_{0.5}$ by 23.0 percentage points and the strongest baseline, ACoT-VLA, by 8.0 points (Tab.~\ref{tab:sim-results}). These results support effective long-horizon manipulation in the evaluated settings.

\noindent\textbf{Short-Horizon Manipulation.}
We evaluate five benchmark tasks: \textit{Take Frame Off Hanger}, \textit{Stack Wine}, and \textit{Water Plants} from RLBench and \textit{Select Poker} and \textit{Select Fruit} from VLABench. Each RLBench task has 50 evaluation trials. The VLABench tasks involve selecting and manipulating an instructed target among visual distractors, with 50 trials per task on each track. Track 1 uses in-distribution settings, while Track 2 uses unseen object categories.

Across the five tasks, Graph2Act-VLA achieved a mean S.R. of 69.0\%, exceeding $\pi_{0.5}$ by 29.2 percentage points and the strongest baseline, ACoT-VLA, by 10.4 points (Tab.~\ref{tab:sim-results}). On the two VLABench tasks, its mean S.R. was 83.0\% on Track 1 and 76.0\% on Track 2, surpassing ACoT-VLA, the strongest baseline on both tracks, by 13.0 and 9.0 percentage points, respectively (Table~\ref{tab:vlabench-tracks}). These results demonstrate its effectiveness in both in-distribution and unseen-category settings on these tasks. Over all seven simulation tasks, its mean S.R. was 62.4\%, exceeding ACoT-VLA by 9.7 points.

\subsection{Real-World Experiment}
\label{sec:real-world-experiment}

\begin{figure}[t]
    \centering
    \includegraphics[width=\columnwidth]{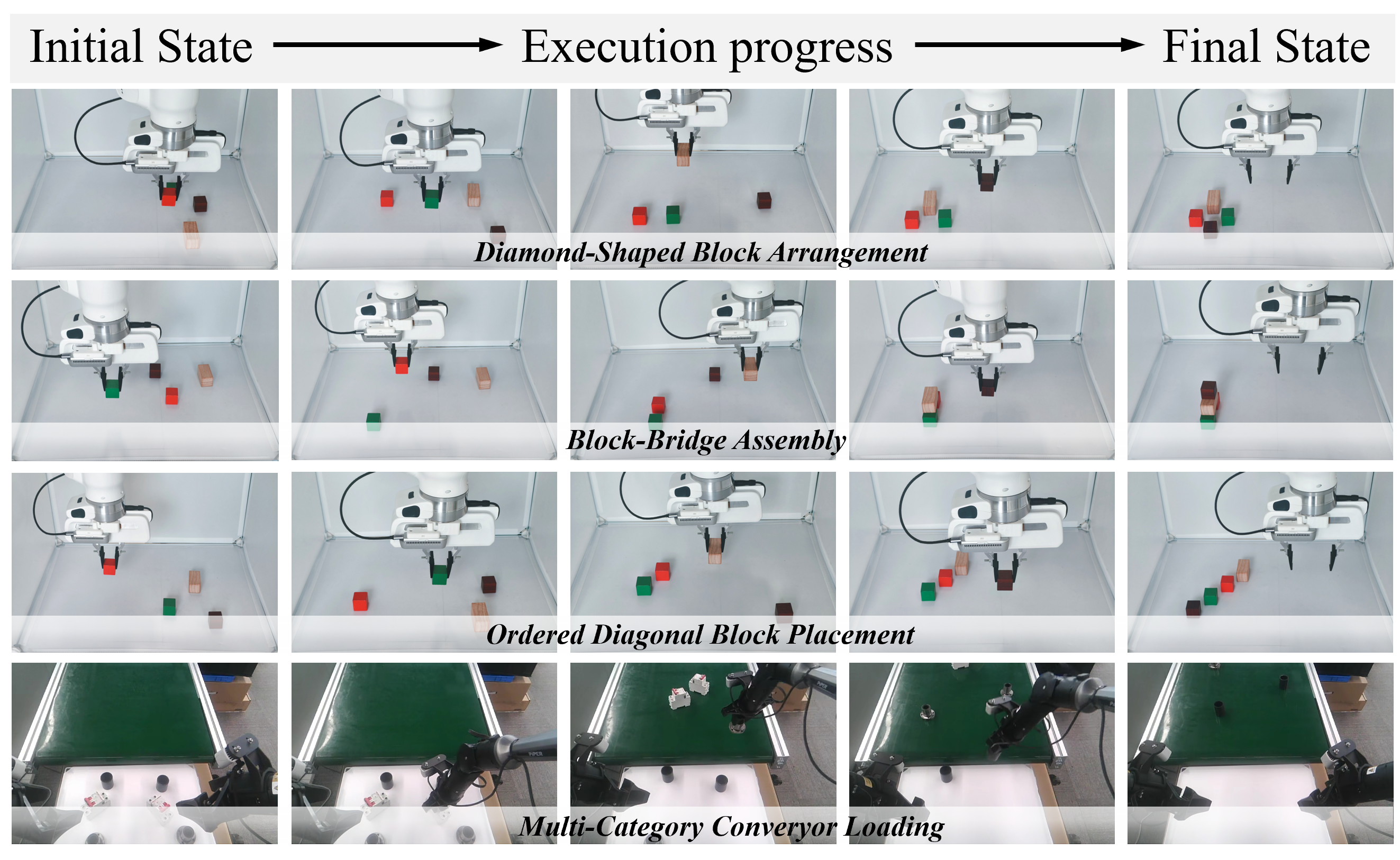}
    \caption{Real-world task executions on Franka Research 3 (top three rows) and the AgileX dual-arm robot (bottom row). Each row progresses from the initial to the final state, left to right.}
    \label{fig:real-world-tasks}
\end{figure}
\begin{table*}[t]
    \centering
    \caption{Cumulative stage success rates and complete-task manipulation success rates (S.R.), in \%, over 50 trials per task. Standard errors accompany only complete-task S.R. B1--B4 denote Franka stages; C1--C3 denote AgileX breaker, bearing, and tube stages, respectively. Avg.\ is the unweighted mean of the four complete-task S.R.\ values. Best results are bold, second-best underlined. $\Delta$ denotes our percentage-point gain over each column's best baseline.}
    \label{tab:real-robot-results}
    \begingroup
    \footnotesize
    \setlength{\tabcolsep}{1.6pt}
    \definecolor{oursband}{RGB}{237,243,251}
    \definecolor{deltaband}{RGB}{248,247,253}
    \definecolor{oursblue}{RGB}{31,78,140}
    \newcommand{\rowband}[1]{%
        \smash{\rlap{\color{#1}%
        \rule[-\dp\strutbox]{\textwidth}{\dimexpr\ht\strutbox+\dp\strutbox\relax}}}}
    \newcommand{\headcell}[1]{\multirow{2}{*}[-0.2ex]{#1}}
    \newcommand{\second}[1]{\underline{#1}}

    \newcommand{\se}[1]{\rlap{\,{\scriptsize$\pm$#1}}}
    \begin{tabular*}{\textwidth}{@{\extracolsep{\fill}}l*{4}{c}c@{\hskip 19pt}*{4}{c}c@{\hskip 19pt}*{4}{c}c@{\hskip 19pt}*{3}{c}c@{\hskip 19pt}c@{}}
        \toprule
        \multicolumn{1}{@{}c}{\headcell{Method}} & \multicolumn{5}{c}{\textbf{\shortstack{Diamond-Shaped\\Block Arrangement}}} & \multicolumn{5}{c}{\textbf{\shortstack{Ordered Diagonal\\Block Placement}}} & \multicolumn{5}{c}{\textbf{\shortstack{Block-Bridge\\Assembly}}} & \multicolumn{4}{c}{\textbf{\shortstack{Multi-Category\\Conveyor Loading}}} & \headcell{\textbf{Avg.}} \\
        \cmidrule(lr){2-6}\cmidrule(lr){7-11}\cmidrule(lr){12-16}\cmidrule(lr){17-20}
        & B1 & B2 & B3 & B4 & \textbf{S.R.} & B1 & B2 & B3 & B4 & \textbf{S.R.} & B1 & B2 & B3 & B4 & \textbf{S.R.} & C1 & C2 & C3 & \textbf{S.R.} & \\
        \midrule
        $\pi_{0}$~\cite{black2024pi0} & 58 & 30 & 12 & 10 & 10\se{4.3} & 56 & 28 & 12 & 8 & 8\se{3.9} & 56 & 26 & 8 & 6 & 6\se{3.4} & 60 & 32 & 16 & 16\se{5.2} & 10.0 \\
        $\pi_{0.5}$~\cite{black2025pi05} & 64 & 56 & 26 & 18 & 18\se{5.5} & 68 & 54 & 26 & 18 & 18\se{5.5} & 54 & 48 & 30 & 22 & 22\se{5.9} & 72 & 46 & 36 & 36\se{6.9} & 23.5 \\
        Textual Subtask & 72 & 54 & 20 & 18 & 18\se{5.5} & 76 & 60 & 28 & 26 & 26\se{6.3} & 68 & 50 & 24 & 24 & 24\se{6.1} & 76 & 70 & 56 & 56\se{7.1} & 31.0 \\
        VLM+$\pi_{0.5}$ & 74 & 58 & 30 & 22 & 22\se{5.9} & 70 & 52 & 30 & 20 & 20\se{5.7} & 68 & 52 & 30 & 20 & 20\se{5.7} & 72 & 66 & 56 & 56\se{7.1} & 29.5 \\
        Subgoal Image~\cite{zhao2025cotvla} & 70 & 60 & 40 & 38 & 38\se{6.9} & \second{82} & \second{72} & 50 & \second{50} & \second{50}\se{7.1} & 78 & 66 & 42 & \second{42} & \second{42}\se{7.1} & \second{92} & \second{82} & \second{74} & \second{74}\se{6.3} & \second{51.0} \\
        ACoT-VLA~\cite{zhong2026acotvla} & \second{80} & \second{72} & \second{70} & \second{52} & \second{52}\se{7.1} & 80 & 64 & \second{56} & 42 & 42\se{7.1} & \second{80} & \second{68} & \second{50} & 32 & 32\se{6.7}
        & \second{92} & \second{82} & 72 & 72\se{6.4} & 49.5 \\
        \midrule
        \rowband{oursband}\textcolor{oursblue}{\textbf{Graph2Act-VLA (Ours)}} & \textbf{86} & \textbf{82} & \textbf{74} & \textbf{70} & \textbf{70}\se{6.5} & \textbf{84} & \textbf{82} & \textbf{76} & \textbf{74} & \textbf{74}\se{6.3} & \textbf{88} & \textbf{72} & \textbf{68} & \textbf{62} & \textbf{62}\se{6.9} & \textbf{98} & \textbf{90} & \textbf{88} & \textbf{88}\se{4.6} & \textbf{73.5} \\
        \rowband{deltaband}$\Delta$ vs.\ best baseline & $+$6 & $+$10 & $+$4 & $+$18 & $+$18 & $+$2 & $+$10 & $+$20 & $+$24 & $+$24 & $+$8 & $+$4 & $+$18 & $+$20 & $+$20 & $+$6 & $+$8 & $+$14 & $+$14 & $+$22.5 \\
        \bottomrule
    \end{tabular*}
    \endgroup
\end{table*}

\noindent\textbf{Setup.}
We evaluate four long-horizon tasks on Franka and AgileX over 50 trials per task (Fig.~\ref{fig:real-world-tasks}). On Franka, we evaluate \textit{Diamond-Shaped Block Arrangement}, \textit{Ordered Diagonal Block Placement}, and \textit{Block-Bridge Assembly} using a 7-DoF Franka Research 3 arm with one wrist-mounted and one fixed external RGB camera. From randomized initial positions, four blocks are arranged into a gapped diamond, placed at equal intervals along a diagonal in a prescribed order, or assembled into a three-dimensional bridge. For \textit{Multi-Category Conveyor Loading}, we use a 14-DoF AgileX dual-arm system with two wrist-mounted RGB cameras and one overhead RGB camera. The robot transfers two circuit breakers, two bearings, and two tubes from a tray to a conveyor in that order. All methods are evaluated using the same initial configurations and success criteria (Appendix~\ref{app:protocol-real-world}).

\noindent\textbf{Results.}
Graph2Act-VLA achieved a mean S.R. of 73.5\% across the four real-world tasks, exceeding $\pi_{0.5}$ by 50.0 percentage points and the strongest baseline, Subgoal Image, by 22.5 points (Tab.~\ref{tab:real-robot-results}). It achieved the highest success rate on every task and at every reported stage. Across the three Franka tasks, its mean cumulative success rate declined by 17.3 percentage points from the first to the fourth stage, compared with 42.7 for $\pi_{0.5}$ and 33.3 for Subgoal Image. These results demonstrate Graph2Act-VLA's effectiveness in long-horizon manipulation.

\begin{figure*}[t]
    \centering
    \includegraphics[width=\textwidth]{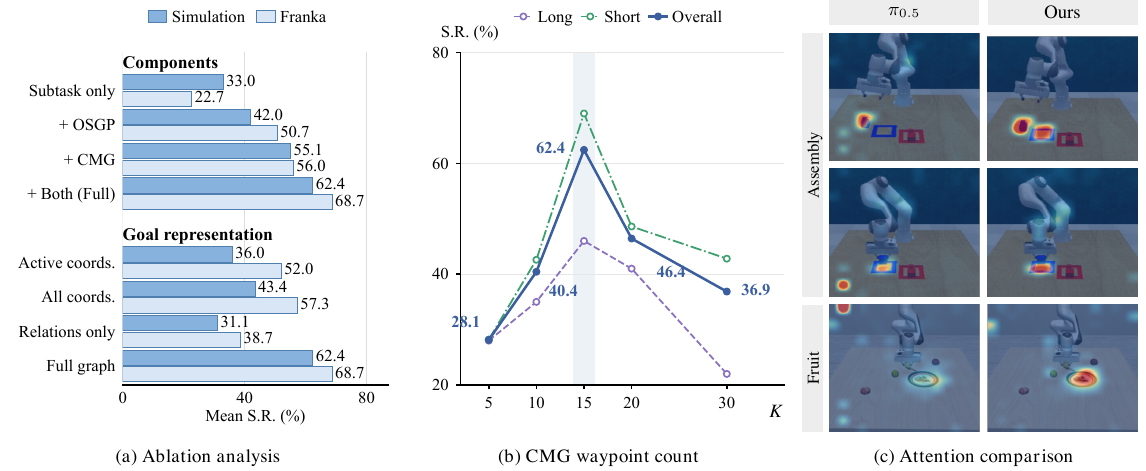}
    \caption{\textbf{Ablations and analyses.} (a)~Component and goal-representation ablations averaged over seven simulation and three Franka tasks. All variants retain the semantic-subtask branch; ``+'' adds components to Subtask only (Textual Subtask). Goal variants retain CMG and directed coupling. (b)~CMG waypoint count with OSGP and directed coupling. Long, Short, and Overall average S.R. over two long-horizon, five short-horizon, and all seven simulation tasks, respectively. Shading marks $K=15$. (c)~Attention on \textit{Hidden Block Assembly} (top two rows) and \textit{Select Fruit} (bottom row), comparing $\pi_{0.5}$ (left) with Graph2Act-VLA (right). Warmer colors indicate higher attention.}
    \label{fig:experimental-analysis}
\end{figure*}

\subsection{Ablation Study}
\label{sec:ablation-study}

\begingroup
\frenchspacing
We examine the contributions of OSGP and CMG and evaluate the goal representation, guidance--action coupling, and waypoint count. Figure~\ref{fig:experimental-analysis}(a,b) summarizes component, goal-representation, and waypoint-count results. Appendix~\ref{app:per-task-ablation} reports per-task results.

\noindent\textbf{Component Ablation.} We evaluate all four combinations of OSGP and CMG. All share the same auxiliary semantic-subtask branch, latent conditioning interface, and training and evaluation protocol. Textual Subtask, with both components disabled, serves as the shared baseline. Across seven simulation tasks, adding OSGP or CMG alone increased mean S.R. from 33.0\% to 42.0\% or 55.1\%, respectively, while using both achieved 62.4\%. Across three Franka tasks, the corresponding means were 22.7\%, 50.7\%, 56.0\%, and 68.7\%. Adding OSGP to CMG further raised mean S.R. by 7.3 percentage points in simulation and 12.7 on Franka, and Full outperformed both single-component variants on every evaluated task, supporting the complementary benefits of stage-goal graphs and coarse motion guidance.

\noindent\textbf{Goal Representation.} We compare goal representations under the same object-aligned token interface and action-generation setup. To examine object coverage, \textit{Active-object coordinates} encode target positions only for entities manipulated in the active stage, while \textit{All-object coordinates} cover all task-defined entities. The latter removes $R_k$ and relational message passing from the Object-Wise Graph Encoder. Across seven simulation tasks, extending object coverage increased mean S.R. from 36.0\% to 43.4\%. Full achieved 62.4\%, exceeding All-object coordinates by 19.0 percentage points and outperforming both coordinate variants on every task. \textit{Relations only}, retaining spatial relations but removing node positions, achieved 31.1\%. These results support encoding positions and relations of objects both manipulated and unmanipulated in the current stage.

\noindent\textbf{Guidance--Action Coupling.} We vary cross-stream attention with synchronous CMG generation, CMG supervision, and all other model components fixed. \textit{Uncoupled} blocks attention in both directions between the CMG and action streams. \textit{Bidirectional} additionally allows CMG queries to attend to action states. Across the seven simulation tasks, directed coupling achieved the highest mean S.R. at 62.4\%, versus 43.1\% for Uncoupled and 39.1\% for Bidirectional (Table~\ref{tab:ablation-per-task-sim}). Uncoupled performed close to OSGP alone (43.1\% vs.\ 42.0\%), indicating that the benefit of CMG depends on directed coupling.

\noindent\textbf{Number of CMG Waypoints.} We evaluate five CMG waypoint counts across the seven simulation tasks. $K=15$ achieved the highest mean S.R. of 62.4\%, compared with 28.1\%, 40.4\%, 46.4\%, and 36.9\% for $K=5,10,20,30$, respectively (Fig.~\ref{fig:experimental-analysis}(b)). We use $K=15$ in the full model.

\noindent\textbf{Intermediate Prediction Accuracy.} We evaluate how closely predicted CMG follows the demonstrated motion over the remaining stage. On 3,200 frames from a held-out validation set of RLBench long-horizon tasks, Full achieved a mean position error of 2.01~cm across all 15 waypoints, including the endpoint, and 0.56~cm at the endpoint (Appendix~\ref{app:cmg-offline}). For OSGP, decoded target positions deviated from the annotated positions by 1.34 to 2.49~cm across tasks (Appendix~\ref{app:prediction-accuracy}).
\par
\endgroup

\subsection{Attention Analysis}
\label{sec:analysis}

\begingroup
\frenchspacing
We compare where Graph2Act-VLA and $\pi_{0.5}$ attend during manipulation, focusing on stage-relevant objects and targets. We measure attention enrichment as the attention mass within an annotated region divided by the fraction of the image area it occupies, so a value above one indicates attention concentrated on that region.

In the intermediate \textit{Hidden Block Assembly} frame, Graph2Act-VLA attended to both the active block and its matching target region, while $\pi_{0.5}$ focused mainly on the block (Fig.~\ref{fig:experimental-analysis}(c)). Across ten paired episodes, Graph2Act-VLA had 2.15 times the attention enrichment of $\pi_{0.5}$ in stage-relevant regions. In the final \textit{Select Fruit} frame, Graph2Act-VLA focused on the target receptacle. Across the analyzed episodes, its attention enrichment was 1.27 and 3.32 times that of $\pi_{0.5}$ in object and target regions, respectively. These results show that Graph2Act-VLA attended more than $\pi_{0.5}$ to stage-relevant objects and target regions.\par
\endgroup

\subsection{Generalization Evaluation}
\label{sec:generalization}

\noindent\textbf{Setup.}
Policies trained on \textit{Color-Consistent Block Stacking} and \textit{Hidden Block Assembly} are evaluated without retraining on four unseen object-count settings and one unseen stage composition, \textit{Unstack and Restack}, with 100 trials per setting. In \textit{Unstack and Restack}, the environment switches the instruction after unstacking is complete. Appendix~\ref{app:simulation-tasks} details the tasks and evaluation protocols.

\noindent\textbf{Results.}
Across the five settings, Graph2Act-VLA achieved a mean S.R. of 29.8\%, exceeding $\pi_{0.5}$ and Subgoal Image by 13.2 and 11.8 percentage points, respectively. These results indicate better average generalization to unseen object counts and stage composition in the evaluated task families. Appendix~\ref{app:per-setting-generalization} reports results for each setting.

\par
\endgroup

\section{Conclusion}
\label{sec:conclusion}

We present Graph2Act-VLA, a unified VLA model that learns object-centric stage goals to guide coarse-to-fine action generation for long-horizon manipulation. Subgoal Object-State Graphs represent the target positions and spatial relations of task-relevant objects at the end of each stage, including those not manipulated in that stage. OSGP learns to predict object-wise representations of these goals from the current policy context. Conditioned on the predicted goals, CMG is jointly generated with dense action chunks to guide fine-grained action generation with coarse motion over the remainder of the stage. Across seven simulation tasks and four real-world tasks, Graph2Act-VLA achieves higher mean success rates than the evaluated baselines in long-horizon simulation, short-horizon simulation, and real-world settings. Ablation studies support the benefits of structured stage-goal representations and coarse-to-fine action generation with directed coupling.

\section*{LLM Usage Statement}
We use ChatGPT to refine the manuscript language, including correcting grammatical errors, and to assist with coding during implementation. Qwen is employed in our data pipeline to automatically generate the stage annotations of the demonstrations, as described in Sec.~\ref{sec:experimental-setup} and Appendix~\ref{app:automatic-annotation}. LLMs did not generate the research ideas, method design, or experimental results.

{
    \small
    \bibliographystyle{ieeenat_fullname}
    \bibliography{references}

\begin{thebibliography}{33}
\providecommand{\natexlab}[1]{#1}
\providecommand{\url}[1]{\texttt{#1}}
\expandafter\ifx\csname urlstyle\endcsname\relax
  \providecommand{\doi}[1]{doi: #1}\else
  \providecommand{\doi}{doi: \begingroup \urlstyle{rm}\Url}\fi

\bibitem[Belkhale et~al.(2024)Belkhale, Ding, Xiao, Sermanet, Vuong, Tompson,
  Chebotar, Dwibedi, and Sadigh]{belkhale2024rth}
Suneel Belkhale, Tianli Ding, Ted Xiao, Pierre Sermanet, Quan Vuong, Jonathan
  Tompson, Yevgen Chebotar, Debidatta Dwibedi, and Dorsa Sadigh.
\newblock {RT-H:} action hierarchies using language.
\newblock In \emph{Proceedings of Robotics: Science and Systems ({RSS})}, 2024.

\bibitem[Black et~al.(2025{\natexlab{a}})Black, Brown, Darpinian, Dhabalia,
  Driess, Esmail, Equi, Finn, Fusai, Galliker, Ghosh, Groom, Hausman, Ichter,
  Jakubczak, Jones, Ke, LeBlanc, Levine, Li{-}Bell, Mothukuri, Nair, Pertsch,
  Ren, Shi, Smith, Springenberg, Stachowicz, Tanner, Vuong, Walke, Walling,
  Wang, Yu, and Zhilinsky]{black2025pi05}
Kevin Black, Noah Brown, James Darpinian, Karan Dhabalia, Danny Driess, Adnan
  Esmail, Michael~Robert Equi, Chelsea Finn, Niccolo Fusai, Manuel~Y. Galliker,
  Dibya Ghosh, Lachy Groom, Karol Hausman, Brian Ichter, Szymon Jakubczak, Tim
  Jones, Liyiming Ke, Devin LeBlanc, Sergey Levine, Adrian Li{-}Bell, Mohith
  Mothukuri, Suraj Nair, Karl Pertsch, Allen~Z. Ren, Lucy~Xiaoyang Shi, Laura
  Smith, Jost~Tobias Springenberg, Kyle Stachowicz, James Tanner, Quan Vuong,
  Homer Walke, Anna Walling, Haohuan Wang, Lili Yu, and Ury Zhilinsky.
\newblock {$\pi_{0.5}$}: a vision-language-action model with open-world
  generalization.
\newblock In \emph{Proceedings of The 9th Conference on Robot Learning}, pages
  17--40. PMLR, 2025{\natexlab{a}}.

\bibitem[Black et~al.(2025{\natexlab{b}})Black, Brown, Driess, Esmail, Equi,
  Finn, Fusai, Groom, Hausman, Ichter, Jakubczak, Jones, Ke, Levine, Li{-}Bell,
  Mothukuri, Nair, Pertsch, Shi, Smith, Tanner, Vuong, Walling, Wang, and
  Zhilinsky]{black2024pi0}
Kevin Black, Noah Brown, Danny Driess, Adnan Esmail, Michael~Robert Equi,
  Chelsea Finn, Niccolo Fusai, Lachy Groom, Karol Hausman, Brian Ichter, Szymon
  Jakubczak, Tim Jones, Liyiming Ke, Sergey Levine, Adrian Li{-}Bell, Mohith
  Mothukuri, Suraj Nair, Karl Pertsch, Lucy~Xiaoyang Shi, Laura Smith, James
  Tanner, Quan Vuong, Anna Walling, Haohuan Wang, and Ury Zhilinsky.
\newblock {$\pi_0$}: A vision-language-action flow model for general robot
  control.
\newblock In \emph{Proceedings of Robotics: Science and Systems ({RSS})},
  2025{\natexlab{b}}.

\bibitem[Chen et~al.(2026)Chen, Bhatia, Glossop, Mathihalli, Tang, Doshi,
  Driess, Pertsch, and Levine]{chen2026steerable}
William Chen, Jagdeep~Singh Bhatia, Catherine Glossop, Nikhil Mathihalli, Andy
  Tang, Ria Doshi, Danny Driess, Karl Pertsch, and Sergey Levine.
\newblock Steerable vision-language-action policies for embodied reasoning and
  hierarchical control.
\newblock In \emph{Proceedings of Robotics: Science and Systems ({RSS})}, 2026.

\bibitem[Darabi and Trivedi(2026)]{darabi2026progalvla}
Nastaran Darabi and Amit~Ranjan Trivedi.
\newblock {ProGAL-VLA}: Grounded alignment through prospective reasoning in
  vision-language-action models.
\newblock In \emph{Proceedings of the IEEE/CVF Conference on Computer Vision
  and Pattern Recognition ({CVPR}) Findings}, pages 9013--9022, 2026.

\bibitem[Fan et~al.(2025)Fan, Bai, Tong, Ding, Zhu, Lu, Dai, Zhao, Liu, Huang,
  Fan, Chen, and Wang]{fan2025longvla}
Yiguo Fan, Shuanghao Bai, Xinyang Tong, Pengxiang Ding, Yuyang Zhu, Hongchao
  Lu, Fengqi Dai, Wei Zhao, Yang Liu, Siteng Huang, Zhaoxin Fan, Badong Chen,
  and Donglin Wang.
\newblock {Long-VLA:} unleashing long-horizon capability of vision language
  action model for robot manipulation.
\newblock In \emph{Proceedings of The 9th Conference on Robot Learning}, pages
  2018--2037. PMLR, 2025.

\bibitem[Gu et~al.(2026)Gu, Liu, Chen, Huang, Wuwu, Li, Liu, Li, Zhang, Jia,
  Heng, and Zhang]{gu2025manualvla}
Chenyang Gu, Jiaming Liu, Hao Chen, Runzhong Huang, Qingpo Wuwu, Xiaoqi Li,
  Zhuoyang Liu, Ying Li, Renrui Zhang, Peng Jia, Pheng{-}Ann Heng, and
  Shanghang Zhang.
\newblock From manuals to actions: A unified {VLA} model for chain-of-thought
  manual generation and robotic manipulation.
\newblock In \emph{Proceedings of the IEEE/CVF Conference on Computer Vision
  and Pattern Recognition ({CVPR})}, pages 13540--13552, 2026.

\bibitem[Hu et~al.(2026)Hu, Zhang, Luo, Guo, Chen, Sun, Feng, Lu, Chen, Zhang,
  Li, and Chen]{hu2026bagelvla}
Yucheng Hu, Jianke Zhang, Yuanfei Luo, Yanjiang Guo, Xiaoyu Chen, Xinshu Sun,
  Kun Feng, Qingzhou Lu, Sheng Chen, Yangang Zhang, Wei Li, and Jianyu Chen.
\newblock {BagelVLA:} enhancing long-horizon manipulation via interleaved
  vision-language-action generation.
\newblock In \emph{Proceedings of Robotics: Science and Systems ({RSS})}, 2026.

\bibitem[Huang et~al.(2026{\natexlab{a}})Huang, Cen, Tan, Quan, Huang, and
  Zhang]{huang2026graphcotvla}
Helong Huang, Min Cen, Kai Tan, Xingyue Quan, Guowei Huang, and Hong Zhang.
\newblock {GraphCoT-VLA}: A {3D} spatial-aware reasoning vision-language-action
  model for robotic manipulation with ambiguous instructions.
\newblock In \emph{Proceedings of the Fortieth {AAAI} Conference on Artificial
  Intelligence {(AAAI-26)}}, pages 18324--18332. {AAAI} Press,
  2026{\natexlab{a}}.

\bibitem[Huang et~al.(2026{\natexlab{b}})Huang, Chen, Li, Pang, Hu, Zhang, Hu,
  Coates, Cao, Quan, Zhang, and Zhang]{huang2026hwm}
Jinbang Huang, Wenyuan Chen, Zhiyuan Li, Oscar Pang, Xiao Hu, Lingfeng Zhang,
  Yuanzhao Hu, Mark Coates, Tongtong Cao, Xingyue Quan, Zhanguang Zhang, and
  Yingxue Zhang.
\newblock {H-WM}: Robotic task and motion planning guided by hierarchical world
  model.
\newblock arXiv preprint arXiv:2602.11291v3, 2026{\natexlab{b}}.

\bibitem[Ichter et~al.(2022)Ichter, Brohan, Chebotar, Finn, Hausman, Herzog,
  Ho, Ibarz, Irpan, Jang, Julian, Kalashnikov, Levine, Lu, Parada, Rao,
  Sermanet, Toshev, Vanhoucke, Xia, Xiao, Xu, Yan, Brown, Ahn, Cortes, Sievers,
  Tan, Xu, Reyes, Rettinghouse, Quiambao, Pastor, Luu, Lee, Kuang, Jesmonth,
  Joshi, Jeffrey, Ruano, Hsu, Gopalakrishnan, David, Zeng, and
  Fu]{ichter2022saycan}
Brian Ichter, Anthony Brohan, Yevgen Chebotar, Chelsea Finn, Karol Hausman,
  Alexander Herzog, Daniel Ho, Julian Ibarz, Alex Irpan, Eric Jang, Ryan
  Julian, Dmitry Kalashnikov, Sergey Levine, Yao Lu, Carolina Parada, Kanishka
  Rao, Pierre Sermanet, Alexander Toshev, Vincent Vanhoucke, Fei Xia, Ted Xiao,
  Peng Xu, Mengyuan Yan, Noah Brown, Michael Ahn, Omar Cortes, Nicolas Sievers,
  Clayton Tan, Sichun Xu, Diego Reyes, Jarek Rettinghouse, Jornell Quiambao,
  Peter Pastor, Linda Luu, Kuang{-}Huei Lee, Yuheng Kuang, Sally Jesmonth,
  Nikhil~J. Joshi, Kyle Jeffrey, Rosario~Jauregui Ruano, Jasmine Hsu, Keerthana
  Gopalakrishnan, Byron David, Andy Zeng, and Chuyuan~Kelly Fu.
\newblock Do as {I} can, not as {I} say: Grounding language in robotic
  affordances.
\newblock In \emph{Proceedings of The 6th Conference on Robot Learning}, pages
  287--318. PMLR, 2022.

\bibitem[James et~al.(2020)James, Ma, Arrojo, and Davison]{james2020rlbench}
Stephen James, Zicong Ma, David~Rovick Arrojo, and Andrew~J. Davison.
\newblock {RLBench:} the robot learning benchmark {\&} learning environment.
\newblock \emph{{IEEE} Robotics and Automation Letters}, 5\penalty0
  (2):\penalty0 3019--3026, 2020.

\bibitem[Kim et~al.(2024)Kim, Pertsch, Karamcheti, Xiao, Balakrishna, Nair,
  Rafailov, Foster, Sanketi, Vuong, Kollar, Burchfiel, Tedrake, Sadigh, Levine,
  Liang, and Finn]{kim2024openvla}
Moo~Jin Kim, Karl Pertsch, Siddharth Karamcheti, Ted Xiao, Ashwin Balakrishna,
  Suraj Nair, Rafael Rafailov, Ethan~Paul Foster, Pannag~R. Sanketi, Quan
  Vuong, Thomas Kollar, Benjamin Burchfiel, Russ Tedrake, Dorsa Sadigh, Sergey
  Levine, Percy Liang, and Chelsea Finn.
\newblock {OpenVLA}: An open-source vision-language-action model.
\newblock In \emph{Proceedings of The 8th Conference on Robot Learning}, pages
  2679--2713. PMLR, 2024.

\bibitem[Lee et~al.(2021)Lee, Lim, Anandkumar, and Zhu]{lee2021adversarial}
Youngwoon Lee, Joseph~J. Lim, Anima Anandkumar, and Yuke Zhu.
\newblock Adversarial skill chaining for long-horizon robot manipulation via
  terminal state regularization.
\newblock In \emph{Conference on Robot Learning, 8-11 November 2021, London,
  UK}, pages 406--416. PMLR, 2021.

\bibitem[Li et~al.(2025)Li, Zhu, Tang, Wen, Zhu, Liu, Li, Cheng, Peng, Peng,
  and Feng]{li2025coavla}
Jinming Li, Yichen Zhu, Zhibin Tang, Junjie Wen, Minjie Zhu, Xiaoyu Liu,
  Chengmeng Li, Ran Cheng, Yaxin Peng, Yan Peng, and Feifei Feng.
\newblock {CoA-VLA}: Improving vision-language-action models via visual-textual
  chain-of-affordance.
\newblock In \emph{Proceedings of the IEEE/CVF International Conference on
  Computer Vision ({ICCV})}, pages 9759--9769, 2025.

\bibitem[Li et~al.(2026{\natexlab{a}})Li, Li, Wang, Wang, and Wang]{li2026tcot}
Xiang Li, Ya-Li Li, Yuan Wang, Huaqiang Wang, and Shengjin Wang.
\newblock {TCoT}: Trajectory chain-of-thoughts for robotic manipulation with
  failure recovery in vision-language-action model.
\newblock In \emph{Proceedings of the Fortieth {AAAI} Conference on Artificial
  Intelligence {(AAAI-26)}}, pages 6486--6494. {AAAI} Press,
  2026{\natexlab{a}}.

\bibitem[Li et~al.(2026{\natexlab{b}})Li, Tang, Zhang, Ren, Zhu, Duan, Shi,
  Zhang, Dong, Yang, Ji, and Zhang]{li2026favla}
Yao Li, Peiyuan Tang, Wuyang Zhang, Haojie Ren, Chengyang Zhu, Yifan Duan,
  Weikai Shi, Xiaodong Zhang, Yuming Dong, Zijiang Yang, Jianmin Ji, and
  Yanyong Zhang.
\newblock {FAVLA}: A force-adaptive multi-rate {VLA} model for contact-rich
  robotic manipulation.
\newblock In \emph{Advances in Neural Information Processing Systems
  ({NeurIPS})}, 2026{\natexlab{b}}.

\bibitem[Liu et~al.(2026)Liu, Chi, Zhang, Xie, Wang, Chen, Ye, Hao, and
  Ding]{liu2026ivlr}
Jinkun Liu, Haohan Chi, Lingfeng Zhang, Yifan Xie, YuAn Wang, Long Chen,
  Hangjun Ye, Xiaoshuai Hao, and Wenbo Ding.
\newblock Thinking in text and images: Interleaved vision--language reasoning
  traces for long-horizon robot manipulation.
\newblock arXiv preprint arXiv:2605.00438, 2026.

\bibitem[Liu et~al.(2025)Liu, Wu, Li, Tan, Chen, Wang, Xu, Su, and
  Zhu]{liu2025rdt1b}
Songming Liu, Lingxuan Wu, Bangguo Li, Hengkai Tan, Huayu Chen, Zhengyi Wang,
  Ke Xu, Hang Su, and Jun Zhu.
\newblock {RDT-1B:} a diffusion foundation model for bimanual manipulation.
\newblock In \emph{Proceedings of the International Conference on Learning
  Representations ({ICLR})}. OpenReview.net, 2025.

\bibitem[Long et~al.(2026)Long, Wang, Song, Zhang, Li, Wang, Wang, Li, Xie,
  Yao, Zhang, Wang, Wang, Lan, Liu, and Li]{qian2026vista}
Qian Long, Yueze Wang, Jiaxi Song, Junbo Zhang, Peiyan Li, Wenxuan Wang, Yuqi
  Wang, Haoyang Li, Shaoxuan Xie, Guocai Yao, Hanbo Zhang, Xinlong Wang,
  Zhongyuan Wang, Xuguang Lan, Huaping Liu, and Xinghang Li.
\newblock Scaling world model for hierarchical manipulation policies.
\newblock arXiv preprint arXiv:2602.10983, 2026.

\bibitem[Mishra et~al.(2024)Mishra, Chen, and Xu]{mishra2025gfc}
Utkarsh~Aashu Mishra, Yongxin Chen, and Danfei Xu.
\newblock Generative factor chaining: Coordinated manipulation with
  diffusion-based factor graph.
\newblock In \emph{Proceedings of The 8th Conference on Robot Learning}, pages
  1461--1472. PMLR, 2024.

\bibitem[Neau et~al.(2025)Neau, Falomir, Santos, Bosser, and
  Buche]{neau2025graspvla}
Ma{\"{e}}lic Neau, Zoe Falomir, Paulo~E. Santos, Anne{-}Gwenn Bosser, and
  C{\'e}dric Buche.
\newblock {GraSP-VLA:} graph-based symbolic action representation for
  long-horizon planning with {VLA} policies.
\newblock arXiv preprint arXiv:2511.04357, 2025.

\bibitem[Ni et~al.(2024)Ni, Hao, Wu, Kou, Liu, Zheng, Wang, and
  Zhuang]{ni2024generate}
Fei Ni, Jianye Hao, Shiguang Wu, Longxin Kou, Jiashun Liu, Yan Zheng, Bin Wang,
  and Yuzheng Zhuang.
\newblock Generate subgoal images before act: Unlocking the chain-of-thought
  reasoning in diffusion model for robot manipulation with multimodal prompts.
\newblock In \emph{Proceedings of the IEEE/CVF Conference on Computer Vision
  and Pattern Recognition ({CVPR})}, pages 13991--14000, 2024.

\bibitem[Yang et~al.(2025)Yang, An, Zhou, and Feng]{yang2025seqvla}
Ran Yang, Zijian An, Lifeng Zhou, and Yiming Feng.
\newblock {SeqVLA:} sequential task execution for long-horizon manipulation
  with completion-aware vision-language-action model.
\newblock arXiv preprint arXiv:2509.14138, 2025.

\bibitem[Yang et~al.(2026)Yang, Chen, Chen, Liang, Liu, Chen, Xu, Liang, Pang,
  Mu, and Luo]{yang2026hivla}
Tianshuo Yang, Guanyu Chen, Yutian Chen, Zhixuan Liang, Yitian Liu, Zanxin
  Chen, Chunpu Xu, Haotian Liang, Jiangmiao Pang, Yao Mu, and Ping Luo.
\newblock {HiVLA:} a visual-grounded-centric hierarchical embodied manipulation
  system.
\newblock arXiv preprint arXiv:2604.14125, 2026.

\bibitem[Zawalski et~al.(2024)Zawalski, Chen, Pertsch, Mees, Finn, and
  Levine]{zawalski2024ecot}
Micha{\l} Zawalski, William Chen, Karl Pertsch, Oier Mees, Chelsea Finn, and
  Sergey Levine.
\newblock Robotic control via embodied chain-of-thought reasoning.
\newblock In \emph{Proceedings of The 8th Conference on Robot Learning}, pages
  3157--3181. PMLR, 2024.

\bibitem[Zhai et~al.(2024)Zhai, Cai, Huang, Di, Manhardt, Tombari, Navab, and
  Busam]{zhai2024sgbot}
Guangyao Zhai, Xiaoni Cai, Dianye Huang, Yan Di, Fabian Manhardt, Federico
  Tombari, Nassir Navab, and Benjamin Busam.
\newblock {SG-Bot}: Object rearrangement via coarse-to-fine robotic imagination
  on scene graphs.
\newblock In \emph{Proceedings of the {IEEE} International Conference on
  Robotics and Automation ({ICRA})}, pages 4303--4310. IEEE, 2024.

\bibitem[Zhang et~al.(2025{\natexlab{a}})Zhang, Xu, Liu, Yu, Li, Gao, Fei, Yin,
  Wu, Jiang, and Qiu]{zhang2025vlabench}
Shiduo Zhang, Zhe Xu, Peiju Liu, Xiaopeng Yu, Yuan Li, Qinghui Gao, Zhaoye Fei,
  Zhangyue Yin, Zuxuan Wu, Yu-Gang Jiang, and Xipeng Qiu.
\newblock {VLABench}: A large-scale benchmark for language-conditioned robotics
  manipulation with long-horizon reasoning tasks.
\newblock In \emph{Proceedings of the IEEE/CVF International Conference on
  Computer Vision ({ICCV})}, pages 11142--11152, 2025{\natexlab{a}}.

\bibitem[Zhang et~al.(2025{\natexlab{b}})Zhang, Liu, Qi, Wang, Yu, Zhang, Dong,
  He, Wang, Zhang, Yi, Zeng, and Jin]{zhang2025dreamvla}
Wenyao Zhang, Hongsi Liu, Zekun Qi, Yunnan Wang, XinQiang Yu, Jiazhao Zhang,
  Runpei Dong, Jiawei He, He Wang, Zhizheng Zhang, Li Yi, Wenjun Zeng, and Xin
  Jin.
\newblock {DreamVLA:} a vision-language-action model dreamed with comprehensive
  world knowledge.
\newblock In \emph{Advances in Neural Information Processing Systems
  ({NeurIPS})}, pages 24195--24228. Curran Associates, Inc.,
  2025{\natexlab{b}}.

\bibitem[Zhang et~al.(2026)Zhang, Luo, Wang, Sheng, Wang, Guo, Ren, Du, Che,
  Cao, Yuan, and Yu]{zhang2026anticipationvla}
Zhilong Zhang, Wenyu Luo, Haonan Wang, Yifei Sheng, Yidi Wang, Hanyuan Guo,
  Haoxiang Ren, Xinghao Du, Yuhan Che, Tongtong Cao, Lei Yuan, and Yang Yu.
\newblock {Anticipation-VLA:} solving long-horizon embodied tasks via
  anticipation-based subgoal generation.
\newblock arXiv preprint arXiv:2605.01772, 2026.

\bibitem[Zhao et~al.(2025)Zhao, Lu, Kim, Fu, Zhang, Wu, Li, Ma, Han, Finn,
  Handa, Lin, Wetzstein, Liu, and Xiang]{zhao2025cotvla}
Qingqing Zhao, Yao Lu, Moo~Jin Kim, Zipeng Fu, Zhuoyang Zhang, Yecheng Wu,
  Zhaoshuo Li, Qianli Ma, Song Han, Chelsea Finn, Ankur Handa, Tsung{-}Yi Lin,
  Gordon Wetzstein, Ming{-}Yu Liu, and Donglai Xiang.
\newblock {CoT-VLA:} visual chain-of-thought reasoning for
  vision-language-action models.
\newblock In \emph{Proceedings of the IEEE/CVF Conference on Computer Vision
  and Pattern Recognition ({CVPR})}, pages 1702--1713, 2025.

\bibitem[Zhen et~al.(2024)Zhen, Qiu, Chen, Yang, Yan, Du, Hong, and
  Gan]{zhen20243dvla}
Haoyu Zhen, Xiaowen Qiu, Peihao Chen, Jincheng Yang, Xin Yan, Yilun Du, Yining
  Hong, and Chuang Gan.
\newblock {3D-VLA:} a {3D} vision-language-action generative world model.
\newblock In \emph{Proceedings of the 41st International Conference on Machine
  Learning}, pages 61229--61245. PMLR, 2024.

\bibitem[Zhong et~al.(2026)Zhong, Liu, Wei, Xiong, Liu, and
  Ren]{zhong2026acotvla}
Linqing Zhong, Yi Liu, Yifei Wei, Ziyu Xiong, Si Liu, and Guanghui Ren.
\newblock {ACoT-VLA}: Action chain-of-thought for vision-language-action
  models.
\newblock In \emph{Proceedings of the IEEE/CVF Conference on Computer Vision
  and Pattern Recognition ({CVPR})}, pages 8152--8162, 2026.

\end{thebibliography}
}

\clearpage
\appendix
This appendix is organized as follows. Sec.~\ref{app:method-details} details the method. Sec.~\ref{app:intermediate-analysis} analyzes the intermediate predictions, robustness to graph labels and layout shifts, and attention, and Secs.~\ref{app:per-task-ablation} and~\ref{app:per-setting-generalization} report per-task ablation and per-setting generalization results. Secs.~\ref{app:automatic-annotation}--\ref{app:task-protocols} describe the 3D graph annotation, data collection, and task and evaluation protocols. Sec.~\ref{app:execution-examples} presents qualitative rollouts, Sec.~\ref{app:model-setup} gives the training and inference setup, Sec.~\ref{app:baselines} describes the baselines, and Sec.~\ref{app:failure-cases} analyzes failure cases.

\section{Method Details}
\label{app:method-details}

\subsection{Graph Representation}
\label{app:graph-tensorization}

This section describes how the annotated graph \(G_k^*\) (Eq.~\eqref{eq:subgoal-graph}) is fed to the Object-Wise Graph Encoder and used as reconstruction targets.

The encoder input contains one record per slot, holding \(e_{k,i}\) and \(p_{k,i}^*\), and one record per unordered slot pair. Physically absent entities and unused slots are masked. The neighborhood indicator \(n_{k,ij}\) connects each valid slot to its \(k_{\mathrm{NN}}\) nearest valid slots and is symmetric: \(n_{k,ij}=1\) if either slot selects the other. A pair record stores \(n_{k,ij}r_{k,ij}\) and serves as the relation input of \(M_\ell\) in Eq.~\eqref{eq:object-wise-graph-encoder}. Explicit distances are thus given only for neighboring pairs, while messages are still computed for all valid pairs. All positions, in meters, are multiplied by a factor of two (Table~\ref{tab:model-configuration}), and we refer to them as scaled coordinates.

The reconstruction targets are the positions of valid slots and the signed displacements \(p_{k,i}^*-p_{k,j}^*\) of valid pairs, with \(i<j\) fixing the sign. Because the displacements are unchanged under a common translation, they supervise the relative layout of the objects, while the node targets supervise their absolute positions.

\subsection{Slot Assignment and Slot Queue}
\label{app:slot-capacity}

The slot capacity \(N\) is fixed before training. For each jointly trained policy (one per task group; Sec.~\ref{app:baselines}), we set \(N\) to the largest number of task-defined entities among its training tasks. During training, if a task has at most \(N\) entities, each entity is assigned a slot according to the task-defined manipulation order and keeps this slot and its reference-point convention across all stages of the task, including stages in which it is not manipulated. The entities of each task are listed in Sec.~\ref{app:annotation-3d-grounding}.

\noindent\textbf{Fewer than \(N\) entities.} Unused slots receive an existence target of zero, as physically absent entities do. Their records are masked in the encoder input (Sec.~\ref{app:graph-tensorization}), and they are excluded from slot alignment and geometric reconstruction. During joint training and deployment, the predicted existence logits form the hard attention mask \(B(\hat e_t)\), which blocks the Action Expert from attending to the graph tokens of these slots (Sec.~\ref{app:condition-token-construction}).

\noindent\textbf{More than \(N\) entities.} We maintain an \(N\)-slot queue containing the highest-priority entities for manipulation, so the graph tracks at most \(N\) entities at a time. Priority follows the remaining manipulation order: at each stage, we scan the remaining steps from the current one and assign the first \(N\) distinct entities that will be directly manipulated to the slots in order of first occurrence. Entities manipulated in the same step are ordered as in the task specification. If fewer than \(N\) such entities remain, the unfilled slots are masked as above. All frames in a stage share the same assignment, which is recomputed at the next stage boundary.

For example, with \(N=2\), the manipulation sequence \(A,B,C\) gives \([A,B]\) in the first stage and \([B,C]\) in the second. For \(A,B,A,C\), the second-stage queue is \([B,A]\) because \(A\) is manipulated again before \(C\). The queue determines which entities appear in the graph, whereas the positions of all queued entities are taken at the endpoint of the current stage. Thus, when the robot manipulates \(B\) under the queue \([B,C]\), both positions refer to the end of the \(B\) stage, and \(C\) is included although it is not manipulated in this stage.

When an entity moves to a different slot, it keeps its own reference point and takes the Learnable Slot Embedding of its new slot. The pair records and reference tokens are rebuilt for the new assignment, and an entity outside the queue has no slot in the current graph. The queue is used only to construct training labels. At deployment, OSGP predicts graph tokens for up to \(N\) highest-priority entities directly from the current policy inputs, without a stage index or queue pointer.

\subsection{Condition Prefix and Geometric Decoder}
\label{app:condition-token-construction}

The semantic branch maps a pooled summary of \(H_t\) to latent states that are decoded into the subtask text, and these states form \(T_t^{\mathrm{sub}}\).

The existence logits define the hard mask \(B(\hat e_t)\): the Action Expert attends to graph token \(i\) only if \(\hat e_{t,i}>0\). This predicted mask is used in both joint training and deployment, so the Action Expert sees the same mask in both. Annotated validity masks are used only on the reference side, in the Object-Wise Graph Encoder and the graph loss (Sec.~\ref{app:objective-components}), and never in the condition prefix.

The shared geometric decoder has a node head, applied to one valid token, and a pair head, applied to two concatenated valid tokens in slot order. Both heads are two-layer MLPs (Table~\ref{tab:model-configuration}) and are applied to reference and predicted tokens with the same targets.

\subsection{CMG Waypoints}
\label{app:cmg-representation}

All experiments use \(K=15\) waypoints; Sec.~\ref{sec:ablation-study} ablates this choice in simulation, and the real-world experiments use the same \(K=15\).

\noindent\textbf{Completion frames.} The recorded frame \(g_k\) marks the completion of stage \(k\). Because stage \(k\) is already complete at this frame, we assign the completion frame of a nonfinal stage to stage \(k+1\). The sample uses \(s_{k+1}^*\), \(G_{k+1}^*\), and a CMG target sampled from \(g_k\) to \(g_{k+1}\). Hence, the zero-displacement target at \(t=g_k\) in Sec.~\ref{sec:cmg} arises only in the final stage. Frames after the final stage has been completed have no CMG target and contribute only to the condition and action losses.

\noindent\textbf{Dual-arm platform.} On AgileX, each waypoint concatenates the left- and right-arm displacements at the same sampling times, with each displacement expressed in the base frame of its own arm:
\[
c_{t,i}^*=\big[x^L(u_i)-x^L(t)\,;\,x^R(u_i)-x^R(t)\big]\in\mathbb R^6,
\]
where \(u_i=t+\tfrac{i}{K}(g_k-t)\) is the sampling time of Eq.~\eqref{eq:cmg-target}, which also defines the single-arm waypoints.

\noindent\textbf{Normalization and embedding.} Following the action normalization of \(\pi_{0.5}\), each coordinate channel of the CMG targets is normalized with its 1st and 99th percentiles, computed for each task group over all waypoints. Each noisy waypoint is linearly projected and receives a learnable type embedding shared by all CMG tokens, together with a sinusoidal embedding of \(i/K\).

\subsection{Training and Deployment}
\label{app:training-deployment}

Training has two phases, graph pretraining and joint policy training, with optimization settings in Sec.~\ref{app:training-setup}. In graph pretraining, we train the Object-Wise Graph Encoder, the Learnable Slot Embeddings, and the shared geometric decoder to reconstruct annotated geometry. During joint policy training, the encoder and slot embeddings are frozen, so the reference tokens serve as fixed alignment targets (Sec.~\ref{sec:training-objectives}). The decoder and all other policy parameters are trained, and the OSGP slot queries remain trainable through \(\bar Q_i^G\) and \(f_{\mathrm{in}}\).

At deployment, each policy call predicts the semantic and graph conditions from the latest images, robot state, and instruction, keeps them fixed during generation, and recomputes them at the next call. The Object-Wise Graph Encoder, geometric decoder, and stage annotations are not used.

\subsection{Joint Generation and Training Objectives}
\label{app:joint-motion-action-generation}
\label{app:objective-components}

The condition-learning loss in Eq.~\eqref{eq:total-objective} consists of a subtask term and a graph term, \(\mathcal L_{\mathrm{cond}}=\mathcal L_{\mathrm{sub}}+\mathcal L_{\mathrm{graph}}\). As in \(\pi_{0.5}\), \(\mathcal L_{\mathrm{sub}}\) is the token-level cross-entropy on the subtask text. \(\mathcal L_{\mathrm{graph}}\) supervises OSGP with the annotated graph. It aligns predicted graph tokens with the reference tokens on valid slots (mean squared error) and classifies existence on all slots (binary cross-entropy). It also requires the shared geometric decoder to reconstruct node positions and pairwise displacements from both predicted and reference tokens (Huber loss).

The generation loss \(\mathcal L_{\mathrm{gen}}\) applies the flow-matching objective of \(\pi_{0.5}\) to the CMG and action streams, which share a flow time but use independent noise (Sec.~\ref{sec:joint-generation}). The CMG term is computed only for frames that do not lie beyond the endpoint of their assigned stage (Sec.~\ref{app:cmg-representation}). At deployment, the two streams are integrated synchronously with the condition prefix fixed, and only \(A_t\) is executed (Algorithm~\ref{alg:deployment-policy-call}). Loss weights are given in Sec.~\ref{app:training-setup}, and flow-time sampling in Table~\ref{tab:model-configuration}.

\begin{algorithm}[tb]
\caption{Graph2Act-VLA policy call at deployment. \(\operatorname{Restore}_C\) and \(\operatorname{Restore}_A\) undo the normalization of CMG (Sec.~\ref{app:cmg-representation}) and actions. Only \(A_t\) is executed.}
\label{alg:deployment-policy-call}
\textbf{Input}: multi-view images $I_t$, robot state $q_t$,\\
\phantom{\textbf{Input}:} task instruction $l$\\
\textbf{Output}: dense action chunk $A_t$
\begin{algorithmic}[1]
\STATE $H_t \leftarrow f_{\mathrm{VLM}}(I_t,q_t,l)$
\STATE $T_t^{\mathrm{sub}}\leftarrow\operatorname{Aux}(H_t)$;\; $(T_t^G,\hat e_t)\leftarrow\operatorname{OSGP}(H_t)$ \COMMENT{in parallel}
\STATE $P_t^{\mathrm{cond}}\leftarrow[H_t;T_t^{\mathrm{sub}};B(\hat e_t)\odot T_t^G]$
\STATE $\widetilde C\sim\mathcal N(0,I)$,\; $\widetilde A\sim\mathcal N(0,I)$ independently;\; $s\leftarrow 1$
\FOR{$j=1,\ldots,10$}
  \STATE $(\hat v^C,\hat v^A)\leftarrow f_{\mathrm{AE}}(P_t^{\mathrm{cond}},\widetilde C,\widetilde A,s)$ \COMMENT{directed coupling}
  \STATE $(\widetilde C,\widetilde A)\leftarrow(\widetilde C-\tfrac{1}{10}\hat v^C,\;\widetilde A-\tfrac{1}{10}\hat v^A)$;\; $s\leftarrow s-\tfrac{1}{10}$
\ENDFOR
\STATE $C_t\leftarrow\operatorname{Restore}_C(\widetilde C)$;\; $A_t\leftarrow\operatorname{Restore}_A(\widetilde A)$
\STATE \textbf{return} $A_t$
\end{algorithmic}
\end{algorithm}

\section{Analysis of Intermediate Predictions}
\label{app:intermediate-analysis}

\subsection{Stage Condition Accuracy}
\label{app:prediction-accuracy}

We evaluate the predicted stage conditions offline on held-out RLBench demonstrations (Sec.~\ref{app:dataset-statistics}), with 20 demonstrations per task. We sample 3,200 frames from the 40 demonstrations of the two long-horizon tasks and 3,200 frames from the 60 demonstrations of the three short-horizon tasks.

\noindent\textbf{Semantic condition.} The decoded subtask text exactly matched the annotation in at least 99.56\% of the evaluated frames in both task groups.

\noindent\textbf{Graph condition.} We apply the trained geometric decoder to the predicted graph tokens and compare the decoded position of each valid slot with its annotated stage-end position. Errors are averaged over valid slots in each frame, then over frames in each task, and finally over tasks with equal weight. The mean position error was 2.49~cm on the long-horizon tasks, below the 3~cm edge of the small blocks (Sec.~\ref{app:simulation-tasks}), and 1.34~cm on the short-horizon tasks. These two group means form the 1.34--2.49~cm range in Sec.~\ref{sec:ablation-study}. Target positions vary considerably across scenes: predicting the training-set mean stage-end position for each task, stage, and object, even with the annotated stage given, gave errors of 18.05~cm and 24.45~cm on the long- and short-horizon tasks, respectively. Together with the near-perfect subtask accuracy, this 7- to 18-fold gap suggests that the graph tokens capture scene-specific target positions that the stage identity alone does not provide.

\subsection{CMG Waypoint Errors}
\label{app:cmg-offline}

We evaluate CMG on 3,200 frames from 40 held-out demonstrations of the two long-horizon RLBench tasks. For each frame, the model generates one CMG trajectory and one action chunk from its predicted stage conditions, following the deployment procedure in Algorithm~\ref{alg:deployment-policy-call}. Reference waypoints are constructed from the demonstration as in training (Sec.~\ref{app:cmg-representation}), including the reassignment of completion frames.

After undoing the normalization (Sec.~\ref{app:cmg-representation}), we compute the Euclidean distance between each predicted waypoint and its reference and average it over the 15 waypoints of each frame, including the endpoint. The mean waypoint error was 2.01~cm, and the mean error at the final waypoint was 0.56~cm (Table~\ref{tab:cmg-offline-accuracy}). For scale, the end effector was on average 32.38~cm from the stage endpoint, so the endpoint error is below 2\% of the remaining distance.

\begin{table}[t]
    \centering
    \caption{CMG waypoint errors on 3,200 held-out frames from two long-horizon RLBench tasks.}
    \label{tab:cmg-offline-accuracy}
    \setlength{\tabcolsep}{3pt}
    \begin{tabular*}{\columnwidth}{@{\extracolsep{\fill}}lrrr@{}}
        \toprule
        Position error (cm) & Mean & Median & P90 \\
        \midrule
        Mean over 15 waypoints & 2.01 & 1.69 & 3.34 \\
        Final waypoint & 0.56 & 0.48 & 0.93 \\
        \bottomrule
    \end{tabular*}
\end{table}

\subsection{Robustness to Graph Labels}
\label{app:label-robustness}

To evaluate robustness to imperfect graph supervision, we train Graph2Act-VLA on \textit{Select Poker} and \textit{Select Fruit} with three kinds of graph labels and evaluate it under the VLABench protocol of the main text (Table~\ref{tab:vlabench-tracks}). With \textit{clean} labels, both tasks have complete graph annotations. With \textit{noisy} labels, we perturb each coordinate of the annotated target positions with independent zero-mean Gaussian noise (\(\sigma=2\)~cm). All frames of the same stage in a demonstration share the perturbed positions, and relations and reconstruction targets are recomputed from them. With \textit{partial} labels, only \textit{Select Poker} has graph annotations, and for \textit{Select Fruit} we omit \(\mathcal L_{\mathrm{graph}}\) while keeping \(\mathcal L_{\mathrm{sub}}\) and \(\mathcal L_{\mathrm{gen}}\) (Sec.~\ref{app:objective-components}).

Clean labels gave a mean success rate of 79.5\%, the mean of the two VLABench tasks in Table~\ref{tab:sim-results}. With noisy and partial labels, Graph2Act-VLA achieved 75.5\% and 75.0\%, both above ACoT-VLA, the strongest baseline on these tasks (68.5\%, the mean over both tracks in Table~\ref{tab:vlabench-tracks}). These results suggest that Graph2Act-VLA remains effective when graph labels are noisy or available for only part of the training tasks.

\subsection{Layout Shifts}
\label{app:robustness}

We test whether the predicted goals follow the observed scene, in particular for objects not manipulated in the current stage. On \textit{Hidden Block Assembly}, we decode the predicted graph tokens at the initial frame of the 100 training scenes and measure the mean position error of the three blocks not manipulated in the first stage. We shift one block stack by 10~cm and compare the decoded positions with both the original and the shifted layout, matching the two stacks by the assignment with the lower error. The decoded positions were closer to the shifted layout in 87 of 100 frames when the shifted stack was the one to be manipulated, and in 91 of 100 frames when it was the other stack. The predicted goals thus follow the observed layout rather than a memorized one, including for objects that are not manipulated in the current stage.

\subsection{Attention Analysis}
\label{app:attention-protocol}

This section details the protocol of the attention analysis in Sec.~\ref{sec:analysis}. We compare Graph2Act-VLA and \(\pi_{0.5}\) on \textit{Hidden Block Assembly}, which requires a sequence of block placements, and on \textit{Select Fruit}, which requires placing a single instructed fruit in a receptacle. Both models receive the same observations, and we analyze the fixed front camera on RLBench and the first of the two external cameras on VLABench (Sec.~\ref{app:simulation-tasks}). For each model, we take the attention from action queries to the image patches of this view and average it over Action Expert layers 12--14, a late band of the 18 layers that is identical for both models, and over all heads, action queries, and ten flow steps. The enrichment of a region is its share of the total attention over the view divided by its share of the image area, so a value above one means that the region receives more attention than its size alone would give.

\noindent\textbf{Hidden Block Assembly.} In each of ten episodes, we sample one frame at 75\% progress of each of the four stages, giving 40 observations. The stage-relevant region is the union of the annotated boxes of the active block and its matching target region. Its mean enrichment was 11.83 for Graph2Act-VLA and 5.51 for \(\pi_{0.5}\), and the enrichment of Graph2Act-VLA was 2.15 times that of \(\pi_{0.5}\).

\noindent\textbf{Select Fruit.} In each of ten episodes, we sample frames at 10\%, 35\%, 65\%, and 90\% progress; the frame shown in the main text is at 90\%. We evaluate the instructed fruit and the target receptacle separately. The enrichment of Graph2Act-VLA was 1.27 and 3.32 times that of \(\pi_{0.5}\) for the fruit and the receptacle, respectively.

In both tasks, Graph2Act-VLA places more attention than \(\pi_{0.5}\) on the regions that define the current stage goal. The largest gain is on the receptacle, which the robot does not grasp but which determines where the stage ends. This is consistent with the graph goal specifying target positions beyond the manipulated object.

\section{Ablation Results by Task}
\label{app:per-task-ablation}

This section reports the per-task results behind the ablations in Sec.~\ref{sec:ablation-study}. Table~\ref{tab:ablation-per-task-sim} covers the seven simulation tasks, and Table~\ref{tab:ablation-per-task-franka} covers the component and goal-representation ablations on the three Franka tasks (Sec.~\ref{app:protocol-real-world}). Table~\ref{tab:goal-variants} specifies the goal-representation variants.

\begin{table}[t]
    \centering\small
    \caption{Configuration of the goal-representation variants. All variants share the semantic-subtask branch, CMG, directed coupling, the OSGP slot queries, the Object-Wise Graph Encoder with the same graph-pretraining schedule, the alignment and existence terms of \(\mathcal L_{\mathrm{graph}}\) with the same weights, and the training data and schedule. ``Active'' denotes the entities manipulated in the current stage. Slots outside the goal are masked, and pairwise messages are enabled only for variants with relation records.}
    \label{tab:goal-variants}
    \setlength{\tabcolsep}{3pt}
    \begin{tabular*}{\columnwidth}{@{\extracolsep{\fill}}lcccc@{}}
        \toprule
        & Active & All-object & Relations & Full \\
        & coord. & coord. & only & graph \\
        \midrule
        Entities in the goal & Active & All & All & All \\
        Node positions & \checkmark & \checkmark & -- & \checkmark \\
        Relation records \(R_k\) & -- & -- & \checkmark & \checkmark \\
        Node reconstruction & \checkmark & \checkmark & -- & \checkmark \\
        Pair reconstruction & -- & -- & \checkmark & \checkmark \\
        \bottomrule
    \end{tabular*}
\end{table}

\begin{table*}[!t]
\begin{minipage}{\textwidth}
    \footnotesize
    \captionsetup{skip=3pt}
    \centering
    \captionof{table}{Component and goal-representation ablations on three Franka tasks. All goal-representation variants retain the semantic-subtask branch and use CMG with directed coupling. Each task entry gives the manipulation success rate (S.R., \%) over 50 trials. Mean S.R. weights the three tasks equally. Bold and underlined values indicate the highest and second-highest results in each column, respectively, with ties marked equally. The shaded + Both (Full) row is the shared reference for both groups.}
    \label{tab:ablation-per-task-franka}
    \begingroup
    \renewcommand{\arraystretch}{0.88}
    \setlength{\tabcolsep}{4pt}
    \newcommand{\tablefocusband}[1]{%
        \smash{\rlap{\color[RGB]{237,243,251}%
        \rule[-\dp\strutbox]{#1}{\dimexpr\ht\strutbox+\dp\strutbox\relax}}}}
    \begin{tabular*}{\textwidth}{@{\extracolsep{\fill}}l*{4}{c}@{}}
        \toprule
        \multirow{2}{*}{Variant}
        & Diamond-Shaped & Ordered Diagonal & Block-Bridge & Mean \\
        & Block Arrangement & Block Placement & Assembly & S.R. \\
        \midrule
        \tablegroup{5}{\textwidth}{Components}
        Subtask only & 18.0 & 26.0 & 24.0 & 22.7 \\
        + OSGP & 46.0 & 50.0 & \underline{56.0} & 50.7 \\
        + CMG & 56.0 & 60.0 & 52.0 & 56.0 \\
        \tablefocusband{\textwidth}\textcolor[RGB]{31,78,140}{\textbf{+ Both (Full)}} & \textbf{70.0} & \textbf{74.0} & \textbf{62.0} & \textbf{68.7} \\
        \tablegroup{5}{\textwidth}{Goal representation}
        Active-object coordinates & 54.0 & 58.0 & 44.0 & 52.0 \\
        All-object coordinates & \underline{60.0} & \underline{62.0} & 50.0 & \underline{57.3} \\
        Relations only & 40.0 & 42.0 & 34.0 & 38.7 \\
        \bottomrule
    \end{tabular*}
    \endgroup
\end{minipage}

\end{table*}

\begin{table*}[!t]
\begin{minipage}{\textwidth}
    \footnotesize
    \centering
    \captionof{table}{Per-task ablation results on seven simulation tasks. All goal-representation variants retain the semantic-subtask branch and use CMG with directed coupling. Entries are manipulation success rates (S.R., \%). Mean S.R. weights the seven tasks equally. Bold and underlined values indicate the highest and second-highest results in each column, respectively, with ties marked equally. The shaded + Both (Full) row is the shared reference across all four groups and uses the full stage-goal graph, directed coupling, and $K=15$ waypoints.}
    \label{tab:ablation-per-task-sim}
    \begingroup
    \renewcommand{\arraystretch}{0.92}
    \setlength{\tabcolsep}{2pt}
    \newcommand{\tablefocusband}[1]{%
        \smash{\rlap{\color[RGB]{237,243,251}%
        \rule[-\dp\strutbox]{#1}{\dimexpr\ht\strutbox+\dp\strutbox\relax}}}}
    \begin{tabular*}{\textwidth}{@{\extracolsep{\fill}}l*{8}{c}@{}}
        \toprule
        & \multicolumn{2}{c}{\textbf{Long-horizon}} & \multicolumn{5}{c}{\textbf{Short-horizon}} & \\
        \cmidrule(lr){2-3}\cmidrule(lr){4-8}
        \multirow{2}{*}{Variant}
        & Color-Consistent & Hidden Block & Take Frame & Stack & Water & Select & Select & Mean \\
        & Block Stacking & Assembly & Off Hanger & Wine & Plants & Poker & Fruit & S.R. \\
        \midrule
        \tablegroup{9}{\textwidth}{Components}
        Subtask only & 20.0 & 24.0 & 36.0 & 66.0 & 24.0 & 26.0 & 35.0 & 33.0 \\
        + OSGP & 28.0 & 40.0 & 48.0 & 78.0 & 24.0 & 51.0 & 25.0 & 42.0 \\
        + CMG & 36.0 & 50.0 & 46.0 & \underline{80.0} & \underline{30.0} & 69.0 & \underline{75.0} & \underline{55.1} \\
        \tablefocusband{\textwidth}\textcolor[RGB]{31,78,140}{\textbf{+ Both (Full)}} & \textbf{40.0} & \underline{52.0} & \underline{66.0} & \textbf{88.0} & \textbf{32.0} & \textbf{81.0} & \textbf{78.0} & \textbf{62.4} \\
        \tablegroup{9}{\textwidth}{Goal representation}
        Active-object coordinates & 14.0 & 42.0 & 18.0 & 74.0 & 16.0 & 58.0 & 30.0 & 36.0 \\
        All-object coordinates & 34.0 & 28.0 & 36.0 & 78.0 & 22.0 & \underline{70.0} & 36.0 & 43.4 \\
        Relations only & 26.0 & 40.0 & 30.0 & 38.0 & 16.0 & 47.0 & 21.0 & 31.1 \\
        \tablegroup{9}{\textwidth}{Guidance--action coupling}
        Uncoupled & 20.0 & 40.0 & 46.0 & 74.0 & 22.0 & 43.0 & 57.0 & 43.1 \\
        Bidirectional & 16.0 & \textbf{58.0} & 38.0 & 64.0 & 16.0 & 32.0 & 50.0 & 39.1 \\
        \tablegroup{9}{\textwidth}{Number of CMG waypoints}
        $K=5$ & 18.0 & 38.0 & 24.0 & 44.0 & 16.0 & 22.0 & 35.0 & 28.1 \\
        $K=10$ & 20.0 & 50.0 & 52.0 & 60.0 & 28.0 & 24.0 & 49.0 & 40.4 \\
        $K=20$ & \underline{38.0} & 44.0 & \textbf{72.0} & 54.0 & 26.0 & 43.0 & 48.0 & 46.4 \\
        $K=30$ & 10.0 & 34.0 & 38.0 & 64.0 & 22.0 & 41.0 & 49.0 & 36.9 \\
        \bottomrule
    \end{tabular*}
    \endgroup
\end{minipage}

\end{table*}

\noindent\textbf{Components.} Adding either OSGP or CMG to \textit{Subtask only} improves mean success on both platforms, and using both performs best on all ten tasks. On \textit{Ordered Diagonal Block Placement}, for example, success rises from 26\% to 50\% with OSGP, to 60\% with CMG, and to 74\% with both.

\noindent\textbf{Goal Representation.} All variants share the components listed in Table~\ref{tab:goal-variants} and differ only in the goal information and reconstruction targets. Extending coordinate goals from the active objects to all task-defined entities improves success on six of seven simulation tasks and all three Franka tasks, supporting goals that include objects not manipulated in the current stage. Consistent with this, the predicted positions of such objects follow their observed layout when a stack is shifted (Sec.~\ref{app:robustness}). With the same object set, the full graph outperforms all-object coordinates on all ten tasks, raising mean success from 43.4\% to 62.4\% in simulation and from 57.3\% to 68.7\% on Franka. On \textit{Hidden Block Assembly}, success rises from 28\% to 52\%. The full graph also outperforms \textit{Relations only} on all ten tasks. Node positions and spatial relations are therefore most effective when encoded together.

\noindent\textbf{Guidance--Action Coupling.} The three variants share synchronous generation and CMG supervision and differ only in cross-stream attention. \textit{Uncoupled} blocks both directions, directed coupling lets action queries attend to CMG states, and \textit{Bidirectional} also lets CMG queries attend to action states. Directed coupling improves over \textit{Uncoupled} on all seven tasks. In contrast, \textit{Uncoupled} (43.1\%) is close to + OSGP (42.0\%), so the benefit of CMG depends on letting the action stream read it. Adding the reverse connection lowers mean success to 39.1\%, with lower success on six of the seven tasks.

\noindent\textbf{Number of CMG Waypoints.} All values of \(K\) cover the same interval and end at the same stage endpoint (Sec.~\ref{app:cmg-representation}), so \(K\) only sets the temporal resolution of the guidance. Mean success peaks at \(K=15\) for both the long- and short-horizon groups (46.0\% and 69.0\%), and \(K=15\) gives the highest success on six of the seven tasks. \(K=15\) remains the best when \textit{Select Poker}, the task most sensitive to \(K\), is excluded (59.3\% vs.\ 47.0\% for \(K=20\)).

\section{Generalization Results}
\label{app:per-setting-generalization}

Table~\ref{tab:generalization-per-setting} reports the per-setting results behind Sec.~\ref{sec:generalization}, and Sec.~\ref{app:protocol-simulation} describes the settings and protocol. Graph2Act-VLA achieved the highest success rate in all four settings with unseen object counts, whether the scene contains fewer objects than during training (\textit{Stack One Color}, \textit{Stack Two Colors}, and \textit{Unstack One Stack}) or more (\textit{Unstack Three Stacks}). On \textit{Unstack and Restack}, which composes unstacking and stacking in a sequence unseen during training, Graph2Act-VLA reached 23\% (Table~\ref{tab:generalization-per-setting}). Averaged over the five settings, Graph2Act-VLA achieved 29.8\%, 13.2 and 11.8 points above \(\pi_{0.5}\) and Subgoal Image, respectively.

\begin{table}[t]
    \footnotesize
    \captionsetup{skip=3pt}
    \renewcommand{\arraystretch}{0.92}
    \centering
    \caption{Generalization results for individual settings. The long-horizon RLBench policies are evaluated without retraining on unseen object counts and an unseen stage composition, with the same 100 seeds for all methods within each setting. Entries are manipulation success rates (S.R., \%). Best and second-best rates in each row are bold and underlined, respectively, including ties.}
    \label{tab:generalization-per-setting}
    \begingroup
    \setlength{\tabcolsep}{4pt}
    \begin{tabular*}{\columnwidth}{@{\extracolsep{\fill}}lccc@{}}
        \toprule
        Setting & $\pi_{0.5}$ & Subgoal Image & \textcolor[RGB]{31,78,140}{\textbf{Graph2Act-VLA}} \\
        \midrule
        \tablegroup{4}{\columnwidth}{Stacking (training: 3 color groups, 6 blocks)}
        Stack One Color & \underline{35.0} & 30.0 & \textbf{50.0} \\
        Stack Two Colors & 3.0 & \underline{9.0} & \textbf{23.0} \\
        \tablegroup{4}{\columnwidth}{Unstacking (training: 2 stacks, 4 blocks)}
        Unstack One Stack & \underline{29.0} & 23.0 & \textbf{46.0} \\
        Unstack Three Stacks & \underline{1.0} & \underline{1.0} & \textbf{7.0} \\
        \tablegroup{4}{\columnwidth}{Unseen stage composition}
        Unstack and Restack & 15.0 & \textbf{27.0} & \underline{23.0} \\
        \midrule
        \smash{\rlap{\color[RGB]{237,243,251}\rule[-\dp\strutbox]{\columnwidth}{\dimexpr\ht\strutbox+\dp\strutbox\relax}}}Average & 16.6 & \underline{18.0} & \textbf{29.8} \\
        \bottomrule
    \end{tabular*}
    \endgroup
\end{table}

\section{3D Graph Annotation}
\label{app:automatic-annotation}

\begin{figure*}[tp]
    \centering
    \includegraphics[width=.92\textwidth]{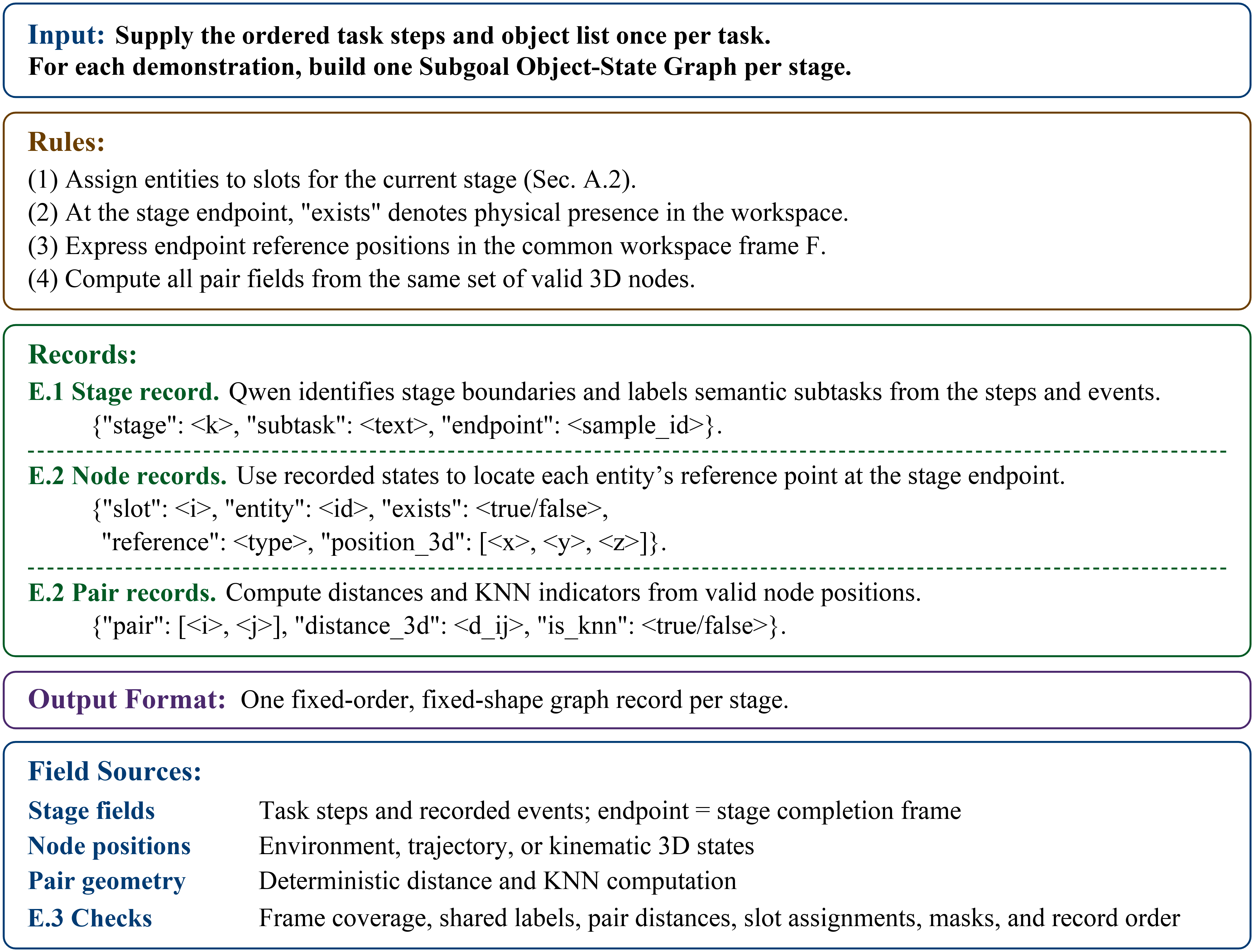}
    \caption{Annotation schema for a demonstration and its stage-level Subgoal Object-State Graphs. Qwen uses the task steps and recorded events to identify stage boundaries and label semantic subtasks. Each graph describes the stage goal at its recorded completion frame \(g_k\). Robot or simulator records provide the geometric evidence for node positions, and deterministic computations on valid nodes provide pair distances and neighborhood indicators. Quality-control criteria cover frame assignments, stage labels, and graph consistency.}
    \label{fig:annotation-template}
\end{figure*}

Our annotation pipeline is rule-guided. Qwen segments each demonstration into stages and labels their subtasks, the graph geometry is computed by deterministic rules from recorded robot or simulator states, and rule-based checks validate both (Fig.~\ref{fig:annotation-template}). No manual 3D labeling is required.

\subsection{Stage Annotation with Qwen}
\label{app:annotation-stages}

For each task, we provide the ordered manipulation steps and the object list once, and all tasks share the same prompt template (Table~\ref{tab:annotation-schema-example} gives an example). For each demonstration, a locally served Qwen3.5-35B-A3B model reads the recorded trajectory, including gripper, end-effector, and simulator events, and uses the camera frames as auxiliary evidence to verify the identified events. It then identifies the stage boundaries and labels each stage \(k\) with its semantic subtask \(s_k^*\). Qwen interprets each event in the context of the current step. For a pick-and-place step, for example, gripper closure marks the grasp, and the subsequent opening at the placement point completes the placement. The endpoint \(g_k\) is the recorded frame at which stage \(k\) is completed: for a placement, the release frame of its last placement (on Franka, the home frame that follows the release; Table~\ref{tab:annotation-schema-example}), and otherwise the frame at which the goal state of the step is reached, such as the card lifted off the table in \textit{Select Poker} or the spout tilted over the plant in \textit{Water Plants}. \(G_k^*\) describes the object configuration at that frame (Sec.~\ref{app:annotation-3d-grounding}). All frames in stage \(k\) share \(s_k^*\), \(g_k\), and \(G_k^*\), except that the completion frame of a nonfinal stage is assigned to the next stage (Sec.~\ref{app:cmg-representation}).

\begin{table*}[tp]
    \centering
    \caption{Stage annotation for \textit{Diamond-Shaped Block Arrangement}. The ordered steps and object list are supplied once per task. For each demonstration, Qwen uses the steps and recorded events to identify stage boundaries and label semantic subtasks. Each stage record links an endpoint frame to its four-slot graph.}
    \label{tab:annotation-schema-example}
    \begin{tabular}{>{\raggedright\arraybackslash}p{0.19\textwidth}p{0.75\textwidth}}
        \toprule
        Field & Value for \textit{Diamond-Shaped Block Arrangement} \\
        \midrule
        \multicolumn{2}{l}{\textbf{Task definition and slot assignment}} \\
        Ordered steps & Place B1 at the rear vertex of the diamond, B2 at the front, B3 at the left, and B4 at the right, in that order. \\
        Object list & The four blocks are B1, B2, B3, and B4. \\
        Slot assignment & Under Sec.~\ref{app:slot-capacity}, slots 1--4 correspond to B1--B4, respectively, throughout the task. \\
        \midrule
        \multicolumn{2}{l}{\textbf{Annotation for each demonstration}} \\
        Stage and semantic subtask & Qwen uses the recorded events to identify the stage for each placement step. For stage \(k\in\{1,2,3,4\}\), \(s_k^*\) specifies block B\(k\) and its assigned vertex. \\
        Endpoint frame & For each placement, \(g_k\) indexes the recorded home frame that marks completion of the step. \\
        Shared stage record & All frames in stage \(k\) share \(k,s_k^*,g_k,G_k^*\). Each node gives its block's reference position at \(g_k\): the position in the placed pose for a block already placed, or in the initial pose for a block still at its starting location. \\
        \bottomrule
    \end{tabular}
\end{table*}

\subsection{3D Graph Construction}
\label{app:annotation-3d-grounding}

Entities are assigned to slots as described in Sec.~\ref{app:slot-capacity}. In the block tasks, the entities are the blocks: six in \textit{Color-Consistent Block Stacking}, four in \textit{Hidden Block Assembly}, and four in each Franka task. In \textit{Multi-Category Conveyor Loading}, they are the six objects. Each remaining task manipulates a single object, and its graph also includes the task-defined target of that object, so that the graph still encodes a spatial relation between the object and its goal. An entity has \(e_{k,i}=1\) if it is physically in the workspace at \(g_k\), including when it is occluded or awaiting manipulation.

\noindent\textbf{Reference positions.} Each node stores the target reference position of its entity at \(g_k\) (Eq.~\eqref{eq:subgoal-graph}): the starting position for an object that has not yet been moved, the placement position for an object that has been placed, and the end-effector position for an object still held at \(g_k\). In simulation, we read these positions from the simulator state at \(g_k\). On the real robots, we read them from the end-effector position: the starting position at the first grasp of the object, the placement position at its last release, and the position of a held object at \(g_k\). All positions in a graph are expressed in one workspace frame, using the known transform from each arm base on the dual-arm platform. Pair distances and displacements are then computed from these positions (Sec.~\ref{app:graph-tensorization}).

\noindent\textbf{RLBench.} For the block tasks, the simulator state at \(g_k\) gives each block's position, including occluded lower blocks in \textit{Hidden Block Assembly}. For the native tasks, the graph contains the manipulated object and the scene target it must reach, such as the rack slot in \textit{Stack Wine} or the pot in \textit{Water Plants}. The manipulated object is represented by its grasp point, a task-defined keypoint, and the scene target is read from the simulator state.

\noindent\textbf{VLABench.} Each graph contains the selected object, identified by gripper closure, and its target position, both read from the simulator state at \(g_k\).

\noindent\textbf{Franka.} Each stage ends at a home frame after its block is released (Table~\ref{tab:annotation-schema-example}), so at every \(g_k\) each block is either at its starting position or already placed, and no block is held.

\noindent\textbf{AgileX.} End-effector positions are obtained by forward kinematics of each arm. A placed object therefore keeps its release position as its placement goal after the conveyor moves it, and it keeps \(e_{k,i}=1\) while it remains in the workspace and receives \(e_{k,i}=0\) once it has left.

\subsection{Quality Control}
\label{app:annotation-3d-validation}

Rule-based checks validate each annotated demonstration before training. For stage records, each prescribed step must have exactly one completion event, completion events must occur in order, the demonstration must complete the final step, and the stage intervals must cover every frame exactly once. For graph records, all positions in a graph must refer to the same endpoint \(g_k\) and workspace frame, pair distances must agree with the node positions, and slot identities, masks, and record order must follow Secs.~\ref{app:graph-tensorization} and~\ref{app:slot-capacity}. On Franka, each block position is also checked against its recorded starting position or its target placement. Demonstrations that fail any check are re-annotated with Qwen and checked again.

\section{Data Collection}
\label{app:data-collection}

\subsection{Dataset Statistics}
\label{app:dataset-statistics}
Table~\ref{tab:task-specific-dataset-statistics} summarizes the training demonstrations for all eleven tasks. All simulation demonstrations are generated with the official benchmark pipelines. RLBench demonstrations come from its motion-planning demonstration generator, using our stage waypoints for the two custom tasks, and VLABench demonstrations are those released with the benchmark. Real-world demonstrations are collected by teleoperation (Sec.~\ref{app:teleoperation}). For the offline analyses in Secs.~\ref{app:prediction-accuracy} and~\ref{app:cmg-offline}, we additionally generate RLBench demonstrations with different scene seeds as a held-out validation set, which is not used for training.

\begin{table*}[t]
    \centering
    \caption{Demonstration statistics by task and robot embodiment. DoF counts the seven arm joints for Franka and the six arm joints and one gripper per arm for AgileX.}
    \label{tab:task-specific-dataset-statistics}
    \small\setlength{\tabcolsep}{3pt}
    \begin{tabular*}{\textwidth}{@{\extracolsep{\fill}}ll l r r r r@{}}
        \toprule
        \shortstack[l]{Platform /\\Benchmark} & Task & Embodiment & DoF & Demonstrations & \shortstack[r]{Recorded\\Steps} & \shortstack[r]{Recording\\Rate (Hz)} \\
        \midrule
        \multicolumn{7}{@{}l}{\textbf{Custom RLBench Tasks}} \\
        RLBench & \textit{Color-Consistent Block Stacking} & Franka Panda & 7 & 100 & 73,359 & 20 \\
        RLBench & \textit{Hidden Block Assembly} & Franka Panda & 7 & 100 & 54,054 & 20 \\
        \midrule
        \multicolumn{7}{@{}l}{\textbf{Benchmark Tasks}} \\
        RLBench & \textit{Take Frame Off Hanger} & Franka Panda & 7 & 100 & 13,113 & 20 \\
        RLBench & \textit{Stack Wine} & Franka Panda & 7 & 100 & 17,970 & 20 \\
        RLBench & \textit{Water Plants} & Franka Panda & 7 & 100 & 11,009 & 20 \\
        VLABench & \textit{Select Poker} & Franka Panda & 7 & 500 & 37,693 & 10 \\
        VLABench & \textit{Select Fruit} & Franka Panda & 7 & 500 & 75,626 & 10 \\
        \midrule
        \multicolumn{7}{@{}l}{\textbf{Real-World Tasks}} \\
        Franka & \textit{Diamond-Shaped Block Arrangement} & Franka Research 3 & 7 & 100 & 101,558 & 15 \\
        Franka & \textit{Ordered Diagonal Block Placement} & Franka Research 3 & 7 & 100 & 103,124 & 15 \\
        Franka & \textit{Block-Bridge Assembly} & Franka Research 3 & 7 & 100 & 100,342 & 15 \\
        AgileX & \textit{Multi-Category Conveyor Loading} & COBOT MAGIC & 14 & 100 & 94,545 & 30 \\
        \bottomrule
    \end{tabular*}
\end{table*}

\subsection{Teleoperation}
\label{app:teleoperation}
\begin{figure*}[!t]
    \centering
    \includegraphics[width=\textwidth]{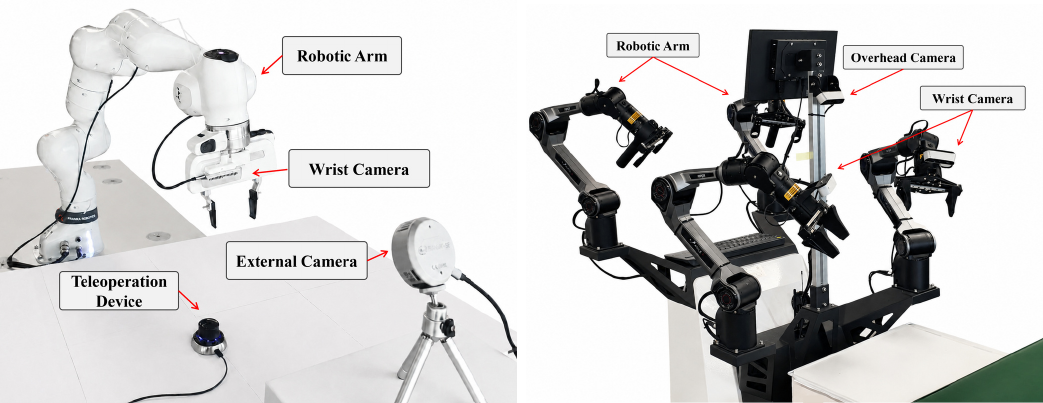}
    \caption{Teleoperation systems used to collect real-world demonstrations.
    Left: the Franka Research 3 system, controlled in end-effector space
    through a SpaceMouse and observed by a wrist-mounted camera and a fixed
    external camera. Right: the AgileX dual-arm leader--follower system, in
    which two leader arms command two follower arms while one overhead camera
    and two wrist-mounted cameras provide the visual input.}
    \label{fig:teleoperation-systems}
\end{figure*}

Figure~\ref{fig:teleoperation-systems} shows the teleoperation systems. On Franka, the operator commands relative end-effector motion with a SpaceMouse, which is mapped to Cartesian pose commands, and the gripper command is recorded together with the pose. On AgileX, the operator moves two leader arms to control the corresponding follower arms, and the system records the joint and gripper commands of each follower arm.

\subsection{Demonstration Recording}
\label{app:data-collection-details}
Each trajectory records one complete demonstration. Before each Franka demonstration, the four blocks are reset to randomized starting positions, and only trajectories whose images, states, actions, timestamps, and grasp events pass integrity checks are used for training. Each frame stores the images from all camera views together with the robot state and action at the same frame index, which also identifies the stage completion frames in Sec.~\ref{app:automatic-annotation}.

Each Franka frame contains a $960\times540$ fixed-camera image, a $640\times480$ wrist-camera image, and seven-dimensional state and action vectors with the layout $(x,y,z,\phi,\theta,\psi,g)$. The state is the current end-effector pose in the robot base frame with the gripper command, and the action is the absolute target pose for the next frame with a binary gripper command. Each AgileX frame contains three $640\times480$ images (overhead, left wrist, and right wrist) and 14-dimensional state and action vectors, each listing the six joint values and the gripper value of the left arm followed by those of the right arm.

\section{Tasks and Evaluation Protocols}
\label{app:task-protocols}
\label{app:evaluation-protocol}

For each task, the manipulation success rate (S.R.) is the fraction of trials in which the robot meets all task objectives. Benchmark tasks use the official RLBench or VLABench success predicates. Custom simulation tasks and real-world tasks require completing all prescribed stages and reaching the final configuration described in Secs.~\ref{app:simulation-tasks} and~\ref{app:protocol-real-world}. In simulation, all methods are evaluated on the same scene seeds for each task. Timeouts, safety terminations, and trials ending before all objectives are met count as failures. For real-world tasks, the cumulative stage success rate is the fraction of all trials that complete the given stage and all preceding ones. Each method is evaluated with a single checkpoint over 50 trials per real-world task, and all trials enter both rates. Task averages weight tasks equally.

\subsection{Simulation Tasks}
\label{app:simulation-tasks}
\begin{figure*}[!t]
    \centering
    \includegraphics[width=\textwidth]{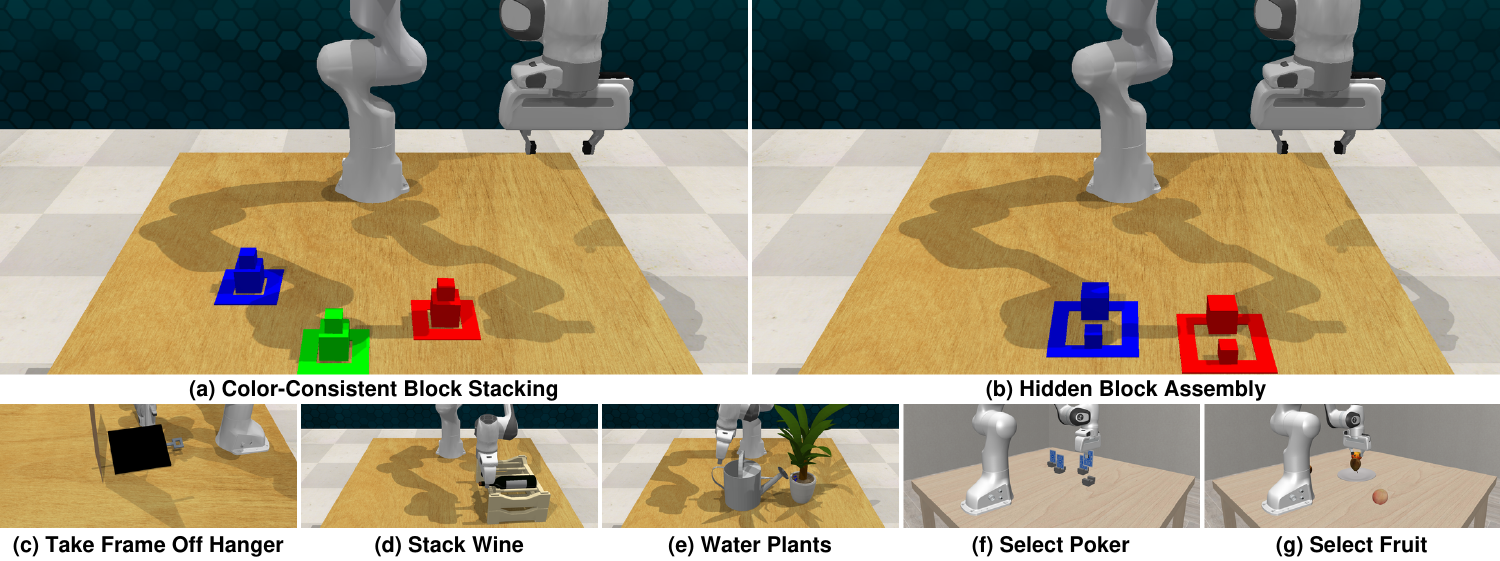}
    \caption{Representative configurations of the simulated evaluation tasks.
    The larger panels show the two custom long-horizon tasks:
    (a)~\textit{Color-Consistent Block Stacking} and
    (b)~\textit{Hidden Block Assembly}. The lower row shows the
    benchmark tasks: (c)~\textit{Take Frame Off Hanger},
    (d)~\textit{Stack Wine}, (e)~\textit{Water Plants},
    (f)~\textit{Select Poker}, and (g)~\textit{Select Fruit}. Each panel shows
    a task configuration rather than a sequence of execution frames.}
    \label{fig:simulation-task-overview}
\end{figure*}

Figure~\ref{fig:simulation-task-overview} shows the seven tasks in our simulation evaluation. Panels (a) and (b) show the two custom long-horizon tasks built from RLBench assets, and panels (c)--(e) show the three RLBench benchmark tasks. Each of these five tasks is evaluated over 50 trials with a simulated Franka Panda that receives RGB images from a fixed front camera and a wrist camera. Panels (f) and (g) show the two tasks from the VLABench primitive fine-tuning suite, each evaluated over 100 trials with two external views and one wrist view.

\noindent\textbf{(a)~Color-Consistent Block Stacking.}
Each episode starts with three color groups at randomized positions. Each
group consists of a large block (5\,cm), a small block (3\,cm), and a placement
region of the same color. To complete the task, the robot must place each large block in its
matching region and stack its small block on top in all three color groups.

\noindent\textbf{(b)~Hidden Block Assembly.}
Each episode starts with a red stack and a blue stack, each containing
a large block (5\,cm) and a small block (3\,cm). Removing the upper block
reveals the lower one. Each placement in the matching color region completes
one stage, and success requires all four blocks to reach their respective
regions. All 100 training demonstrations use two stacks of two blocks each.
The end of this section describes five generalization settings
derived from tasks (a) and (b).

\noindent\textbf{(c)~Take Frame Off Hanger.}
The robot grasps the frame, lifts it clear of the hanger, and places it on
the work surface without catching it on the hanger again.

\noindent\textbf{(d)~Stack Wine.}
The robot picks up the wine bottle, aligns it with the rack opening, and
inserts it into the rack.

\noindent\textbf{(e)~Water Plants.}
The robot lifts the watering can and tilts its spout over the plant to water it.

\noindent\textbf{(f)~Select Poker.}
The robot selects the instructed card from among the distractors and lifts it off the table.

\noindent\textbf{(g)~Select Fruit.}
The robot selects the fruit named in the instruction from among the
distractors and places it in the designated container.

For both \textit{Select Poker} and \textit{Select Fruit}, we run 50 trials on
Track 1 under in-distribution conditions and 50 on Track 2 with object
categories unseen during training. The main text reports each task's success
rate averaged over the two tracks. Table~\ref{tab:vlabench-tracks} gives the
track-specific rates and the two-task mean for each track.

\begin{figure*}[!t]
    \centering
    \includegraphics[width=.86\textwidth]{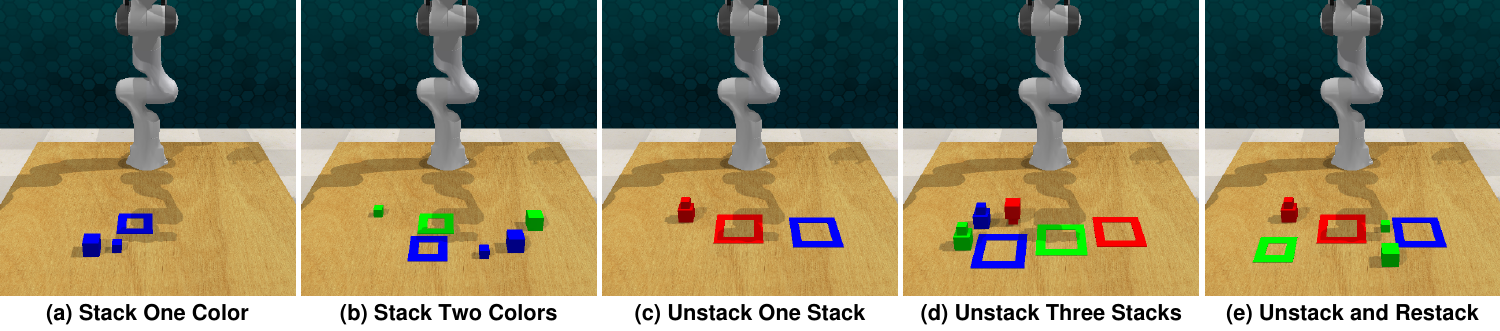}
    \caption{Initial configurations of (a) \textit{Stack One Color}, (b) \textit{Stack Two Colors}, (c) \textit{Unstack One Stack}, (d) \textit{Unstack Three Stacks}, and (e) \textit{Unstack and Restack}.}
    \label{fig:generalization-settings}
\end{figure*}

\phantomsection\label{app:protocol-simulation}\noindent\textbf{Generalization settings.} Figure~\ref{fig:generalization-settings} shows the initial configurations for
the five generalization settings. In (a)--(d), the number of color groups or
stacks differs from that used to train the corresponding RLBench task.
In (e), the robot must unstack one group of blocks and then stack a second
group in a sequence unseen during training. For each method, we train one policy jointly on
\textit{Color-Consistent Block Stacking} and \textit{Hidden Block Assembly}
and use a single checkpoint to evaluate all five settings without retraining. The slot capacity \(N\) of the jointly trained policy is unchanged, and the graph slots follow Sec.~\ref{app:slot-capacity}.
Within each setting, all methods are evaluated on the same set of 100 scene seeds, one trial per seed.

In \textit{Color-Consistent Block Stacking}, each training episode contains
three color groups (red, lime green, and blue). Each group consists of a
large block, a small block, and a matching placement region. \textit{Stack
One Color} (Fig.~\ref{fig:generalization-settings}a) uses one color sampled
from this palette per episode, while \textit{Stack Two Colors}
(Fig.~\ref{fig:generalization-settings}b) uses two distinct colors. The
robot must place each large block in its matching region and stack the
corresponding small block on top.

Training episodes for \textit{Hidden Block Assembly} contain two stacks of
two blocks each, one red and one blue. \textit{Unstack One Stack}
(Fig.~\ref{fig:generalization-settings}c) retains both placement regions
but starts with a single red or blue stack. \textit{Unstack Three Stacks}
(Fig.~\ref{fig:generalization-settings}d) adds a lime-green stack and a
matching region to the training configuration. All stacks must be dismantled and all blocks placed in their matching regions.

In \textit{Unstack and Restack} (Fig.~\ref{fig:generalization-settings}e),
the initial two-block stack, a separate pair of lime-green blocks, and their
placement regions are all present from the start. Once the robot has placed
both blocks from the initial stack in their matching region, the environment
switches the instruction to stacking the green pair. Success requires the
first pair to remain in place, the smaller green block to rest on the larger
one in the green region, and the gripper to be empty. No training
demonstration combines these two phases.
Figure~\ref{fig:generalization-demos} shows a successful rollout of Graph2Act-VLA in each setting.

\subsection{Real Robot Tasks}
\label{app:protocol-real-world}
\begin{table}[t]
\centering\small
\captionsetup{position=top,skip=4pt}
\caption{Platform-specific policy configurations. Abs EEF and Abs Joint denote absolute end-effector pose and absolute joint position control, respectively. Action horizon counts actions predicted per policy call.}
\label{tab:action-horizons}
\setlength{\tabcolsep}{2pt}
\begin{tabular*}{\columnwidth}{@{\extracolsep{\fill}}llrrr@{}}
\toprule
\shortstack[l]{Platform /\\Benchmark} & \shortstack[l]{Action\\Space} & \shortstack[r]{Action\\Horizon} & \shortstack[r]{Global\\Batch Size} & \shortstack[r]{Joint Training\\Steps} \\
\midrule
RLBench & Abs EEF & 10 & 16 & 60,000 \\
VLABench & Abs EEF & 10 & 16 & 20,000 \\
Franka & Abs EEF & 10 & 16 & 60,000 \\
AgileX & Abs Joint & 10 & 16 & 60,000 \\
\bottomrule
\end{tabular*}
\end{table}

\begin{table}[!t]
    \centering\footnotesize
    \caption{Architecture and generation settings of Graph2Act-VLA. The Object-Wise Graph Encoder and geometric decoder are used only during training.}
    \label{tab:model-configuration}
    \setlength{\tabcolsep}{3pt}
    \begin{tabular*}{\columnwidth}{@{\extracolsep{\fill}}l>{\raggedright\arraybackslash}p{0.6\columnwidth}@{}}
\toprule
\textbf{Module} & \textbf{Configuration} \\
\midrule
\rowcolor{black!10}\multicolumn{2}{l}{\textbf{Vision-Language Model}} \\
Backbone & PaliGemma 3B, initialized from \(\pi_{0.5}\) \\
Total parameters & 2.92B \\
Vision encoder & 27 layers, hidden 1152, FFN 4304 \\
Language transformer & 18 layers, hidden 2048, FFN 16384 \\
Attention & Grouped-query, 8 query heads, 1 key-value head, head dimension 256 \\
\midrule
\rowcolor{black!10}\multicolumn{2}{l}{\textbf{Action Expert}} \\
Parameters & 300M \\
Transformer & 18 layers, hidden 1024, FFN 4096 \\
Attention & Grouped-query, 8 query heads, 1 key-value head, head dimension 256 \\
CMG input projection & 3D per arm \(\rightarrow\) 1024 \\
CMG output projection & 1024 \(\rightarrow\) 3D per arm \\
\midrule
\rowcolor{black!10}\multicolumn{2}{l}{\textbf{Object-Wise Graph Encoder}} \\
Parameters & 0.35M \\
Message passing & 2 rounds, hidden 128 \\
Output projection & 128 \(\rightarrow\) 2048 \\
\midrule
\rowcolor{black!10}\multicolumn{2}{l}{\textbf{OSGP}} \\
Parameters & 8.4M \\
Slot queries & One 2048-dimensional query per slot \\
Projections & Query input and graph token, 2048 \(\rightarrow\) 2048 \\
Existence head & 2048 \(\rightarrow\) 1 \\
Slot embeddings & One 2048-dimensional embedding per slot, shared with the graph encoder \\
\midrule
\rowcolor{black!10}\multicolumn{2}{l}{\textbf{Geometric Decoder}} \\
Parameters & 1.57M \\
Node / pair head & 2048 \(\rightarrow\) 256 \(\rightarrow\) 3 / 4096 \(\rightarrow\) 256 \(\rightarrow\) 3, GELU \\
\midrule
\rowcolor{black!10}\multicolumn{2}{l}{\textbf{Graph Targets and Generation}} \\
Neighborhood & \(k_{\mathrm{NN}}=2\), symmetric \\
Coordinate scale & \(\times 2\) (scaled coordinates) \\
CMG waypoints & \(K=15\); per-channel q01/q99 normalization per task group \\
Flow time & Shared by CMG and actions; \mbox{\(s=0.001+0.999u\)}, \mbox{\(u\sim\mathrm{Beta}(1.5,1)\)} \\
Integration & 10 Euler steps from \(s=1\) to \(s=0\) \\
\bottomrule
\end{tabular*}
\end{table}

\begin{table}[!t]
\centering\footnotesize
    \caption{VLABench success rates (\%), with 50 trials per task and track. Track~1 is in distribution, and Track~2 uses unseen object categories. Means weight both tasks equally. Each column marks the best in bold and second best by underlining.}
    \label{tab:vlabench-tracks}
    \setlength{\tabcolsep}{2pt}
    \begin{tabular*}{\columnwidth}{@{\extracolsep{\fill}}l*{6}{c}@{}}
        \toprule
        \multirow{2}{*}{Method} & \multicolumn{3}{c}{Track 1 (in distribution)} & \multicolumn{3}{c}{Track 2 (unseen categories)} \\
        \cmidrule(lr){2-4}\cmidrule(lr){5-7}
        & \begin{tabular}{@{}c@{}}Select\\Poker\end{tabular} & \begin{tabular}{@{}c@{}}Select\\Fruit\end{tabular} & Mean & \begin{tabular}{@{}c@{}}Select\\Poker\end{tabular} & \begin{tabular}{@{}c@{}}Select\\Fruit\end{tabular} & Mean \\
        \midrule
        $\pi_{0}$ & 2.0 & 6.0 & 4.0 & 0.0 & 4.0 & 2.0 \\
        $\pi_{0.5}$ & 30.0 & 42.0 & 36.0 & 26.0 & 40.0 & 33.0 \\
        Textual Subtask & 22.0 & 28.0 & 25.0 & 30.0 & 42.0 & 36.0 \\
        VLM+$\pi_{0.5}$ & 56.0 & 20.0 & 38.0 & 36.0 & 8.0 & 22.0 \\
        Subgoal Image & 62.0 & 18.0 & 40.0 & 46.0 & 28.0 & 37.0 \\
        ACoT-VLA & \underline{86.0} & \underline{54.0} & \underline{70.0} & \underline{66.0} & \underline{68.0} & \underline{67.0} \\
        \midrule
        \smash{\rlap{\color[RGB]{237,243,251}\rule[-\dp\strutbox]{\columnwidth}{\dimexpr\ht\strutbox+\dp\strutbox\relax}}}\textcolor[RGB]{31,78,140}{\textbf{Graph2Act-VLA}} & \textbf{92.0} & \textbf{74.0} & \textbf{83.0} & \textbf{70.0} & \textbf{82.0} & \textbf{76.0} \\
        \bottomrule
    \end{tabular*}

\end{table}

\begin{figure*}[!t]
    \centering
    \includegraphics[width=\textwidth]{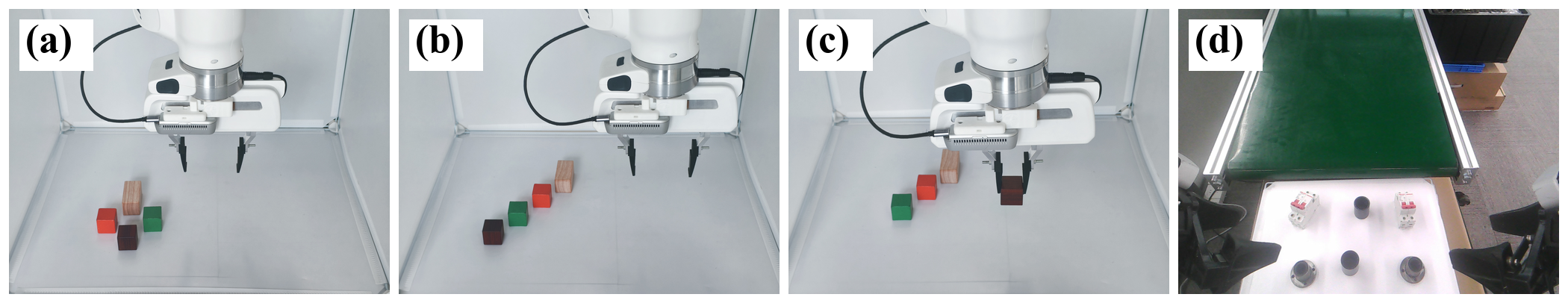}
    \caption{Example initial layouts for real-world evaluation. (a)~\textit{Diamond-Shaped Block Arrangement},
    (b)~\textit{Ordered Diagonal Block Placement}, and
    (c)~\textit{Block-Bridge Assembly} are executed on the Franka platform;
    (d)~\textit{Multi-Category Conveyor Loading} is executed on the AgileX
    dual-arm platform.}
    \label{fig:real-world-task-overview}
\end{figure*}

Figure~\ref{fig:real-world-task-overview} shows example initial layouts for the four tasks, and Figure~\ref{fig:real-world-demonstrations} shows the recorded task sequences. The Franka policy receives the fixed external and wrist camera images, and the AgileX policy receives the overhead and both wrist camera images (Sec.~\ref{app:data-collection-details}). For each task, all methods are evaluated on the same set of randomized initial layouts with the same success criteria, and the target placement regions remain fixed across trials.

In each Franka trial, the four blocks start at random positions within a designated tabletop region. A stage is complete when the robot achieves the stage goal while the configurations established in earlier stages remain intact. The final arrangement is assessed after the last release, once the gripper is clear of the objects, and a block is in its assigned region when its center lies within the region.

\noindent\textbf{(a)~Diamond-Shaped Block Arrangement.}
The robot places the four blocks one at a time in fixed target regions at the
rear, front, left, and right vertices of a diamond. Each block must occupy its
assigned region, with a visible gap between every pair of adjacent blocks.

\noindent\textbf{(b)~Ordered Diagonal Block Placement.}
The robot places the four blocks in a prescribed order into four evenly spaced target regions along a fixed diagonal. We verify the placement order from the trial recording. Each block must finish in its assigned region.

\noindent\textbf{(c)~Block-Bridge Assembly.}
The robot positions two cubes as separate pillars, lays a rectangular beam
across them, and places the final cube on top. After the gripper withdraws,
both pillars must still support the beam, and the top cube must stay
on it until the end of the trial.

\noindent\textbf{(d)~Multi-Category Conveyor Loading.}
The AgileX dual-arm robot loads two circuit breakers, two bearings, and two
tubes from the supply tray onto the conveyor, in that order. Success requires
all six objects to be released onto the conveyor in the prescribed category
order, which we verify from the trial recording. In Table~\ref{tab:real-robot-results}, stages C1, C2, and C3 end after both circuit breakers, both bearings, and both tubes have been loaded, respectively.

\section{Qualitative Rollouts}
\label{app:execution-examples}

\begin{figure*}[p]
    \begin{minipage}[t][.995\textheight][s]{\textwidth}
    \centering
    \includegraphics[width=\textwidth]{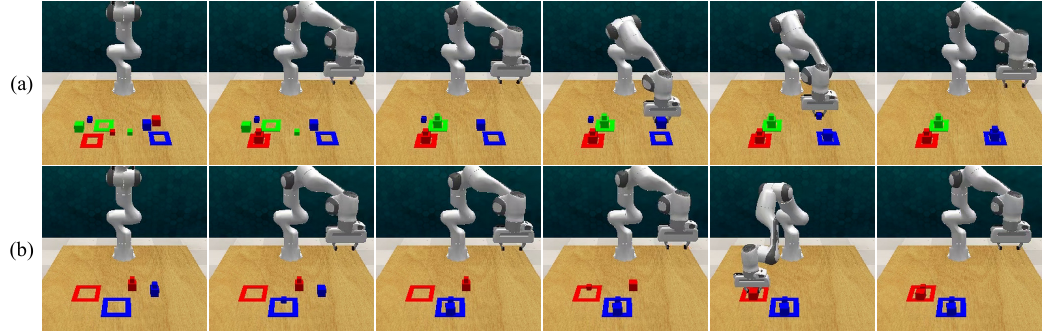}
    \caption{Rollouts of Graph2Act-VLA on (a)~\textit{Color-Consistent Block Stacking} and (b)~\textit{Hidden Block Assembly}. Each row follows one episode.}
    \label{fig:long-horizon-simulation-demonstrations}
    \vfill
    \includegraphics[width=\textwidth]{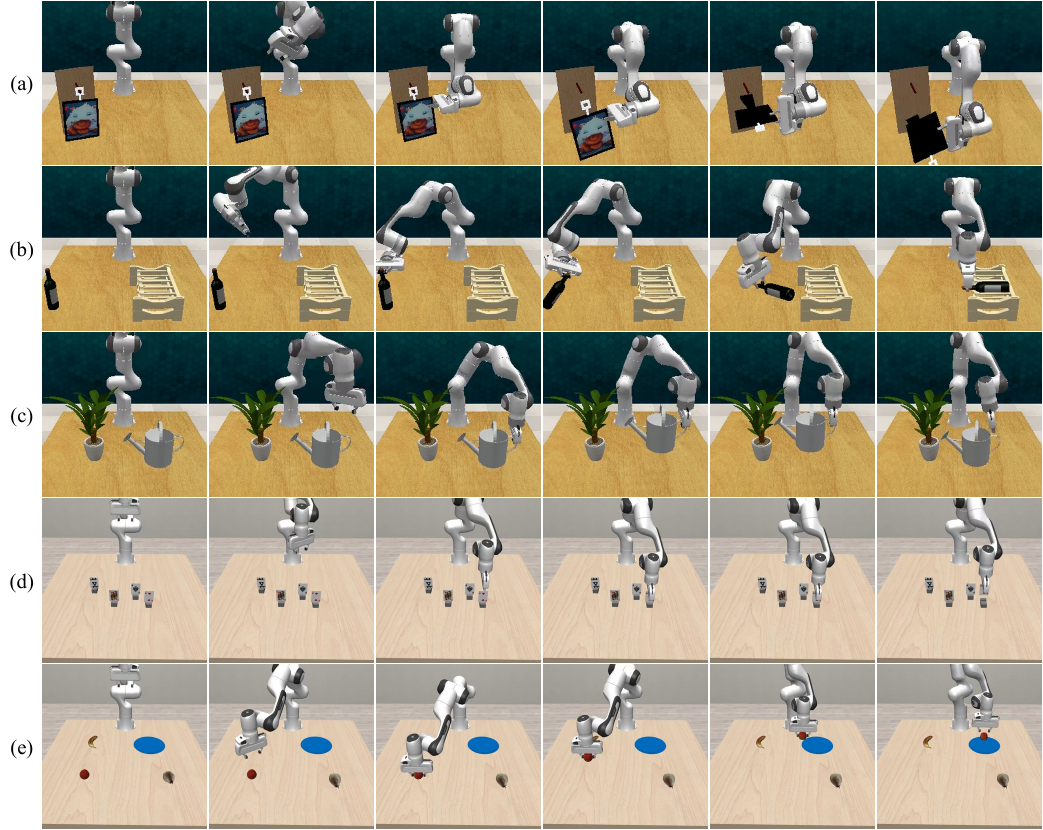}
    \caption{Rollouts of Graph2Act-VLA on the benchmark tasks: (a)~\textit{Take Frame Off Hanger},
    (b)~\textit{Stack Wine}, (c)~\textit{Water Plants}, (d)~\textit{Select Poker},
    and (e)~\textit{Select Fruit}. Time progresses from left to right.}
    \label{fig:benchmark-native-simulation-demonstrations}
    \end{minipage}
\end{figure*}

\begin{figure*}[t]
    \centering
    \newcommand{\generalizationrow}[2]{%
        \includegraphics[width=\textwidth,trim=0 #1 0 #2,clip]{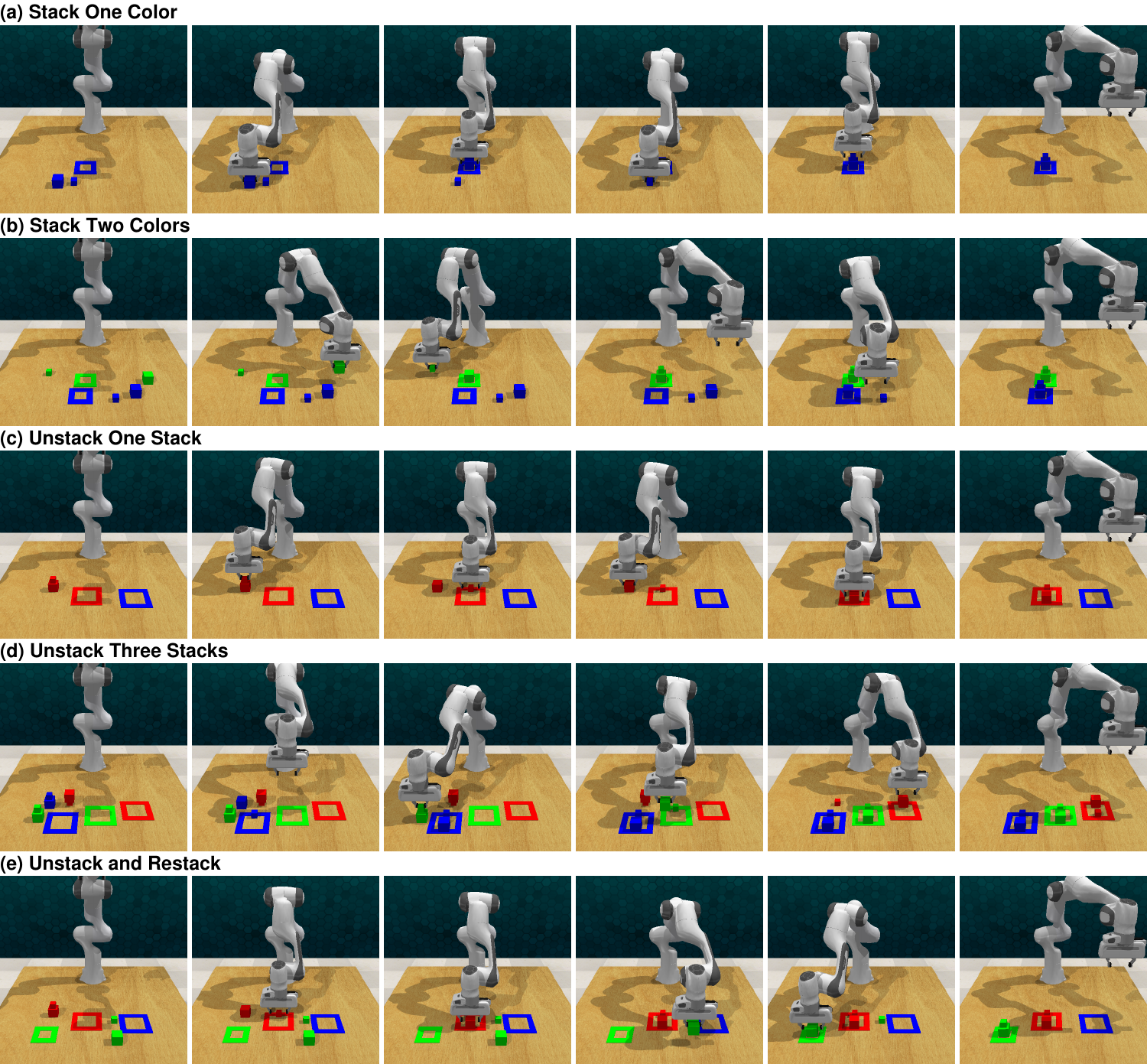}\par
    }
    \generalizationrow{534.6bp}{0bp}\vspace{9pt}
    \generalizationrow{401.1bp}{134.7bp}\vspace{9pt}
    \generalizationrow{267.6bp}{268.2bp}\vspace{9pt}
    \generalizationrow{134.1bp}{401.7bp}\vspace{9pt}
    \generalizationrow{0bp}{535.2bp}
    \caption{Rollouts of Graph2Act-VLA in the five generalization settings, in the same order as Fig.~\ref{fig:generalization-settings}. Each row progresses from the initial configuration on the left to task completion on the right. In the last row, the robot unstacks the red blocks before stacking the green pair. Section~\ref{app:protocol-simulation} defines the five settings.}
    \label{fig:generalization-demos}
\end{figure*}

\begin{figure*}[t]
    \centering
    \includegraphics[width=.98\textwidth]{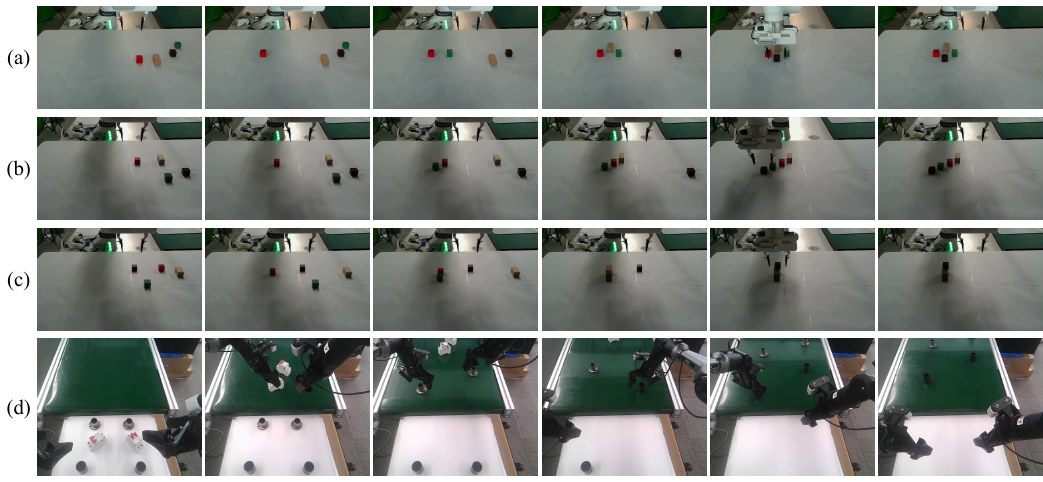}
    \caption{Real-world rollouts of Graph2Act-VLA recorded by an external scene camera, with time progressing from left to right. The intermediate panels show the object configuration at successive stage endpoints, and the last panels show the final stage. The rows show (a)~\textit{Diamond-Shaped Block Arrangement},
    (b)~\textit{Ordered Diagonal Block Placement}, (c)~\textit{Block-Bridge Assembly},
    and (d)~\textit{Multi-Category Conveyor Loading}.}
    \label{fig:real-world-demonstrations}
\end{figure*}

Figures~\ref{fig:long-horizon-simulation-demonstrations}--\ref{fig:real-world-demonstrations} illustrate representative executions of Graph2Act-VLA on all tasks. Each row follows one episode from the initial state on the left to task completion on the right. In the long-horizon RLBench tasks (Fig.~\ref{fig:long-horizon-simulation-demonstrations}), the policy completes the placements stage by stage, and blocks placed in earlier stages stay in their regions while later blocks are placed. In the benchmark tasks (Fig.~\ref{fig:benchmark-native-simulation-demonstrations}), it completes each task from the initial reach, including selecting the instructed card or fruit among distractors in VLABench. In the generalization settings (Fig.~\ref{fig:generalization-demos}; Sec.~\ref{app:protocol-simulation}), it completes tasks with fewer or more blocks than in training and the unseen unstack-then-restack sequence. In the real-world tasks (Fig.~\ref{fig:real-world-demonstrations}), the intermediate panels show the object configuration at successive stage endpoints. On Franka, earlier placements remain intact as later blocks are added to form the diamond, the diagonal, or the bridge. On AgileX, the six objects are loaded onto the conveyor in the prescribed category order. These executions complement the quantitative results in Tables~\ref{tab:sim-results} and~\ref{tab:real-robot-results} and Table~\ref{tab:generalization-per-setting}.

\begin{figure*}[t]
    \centering
    \includegraphics[width=.86\textwidth]{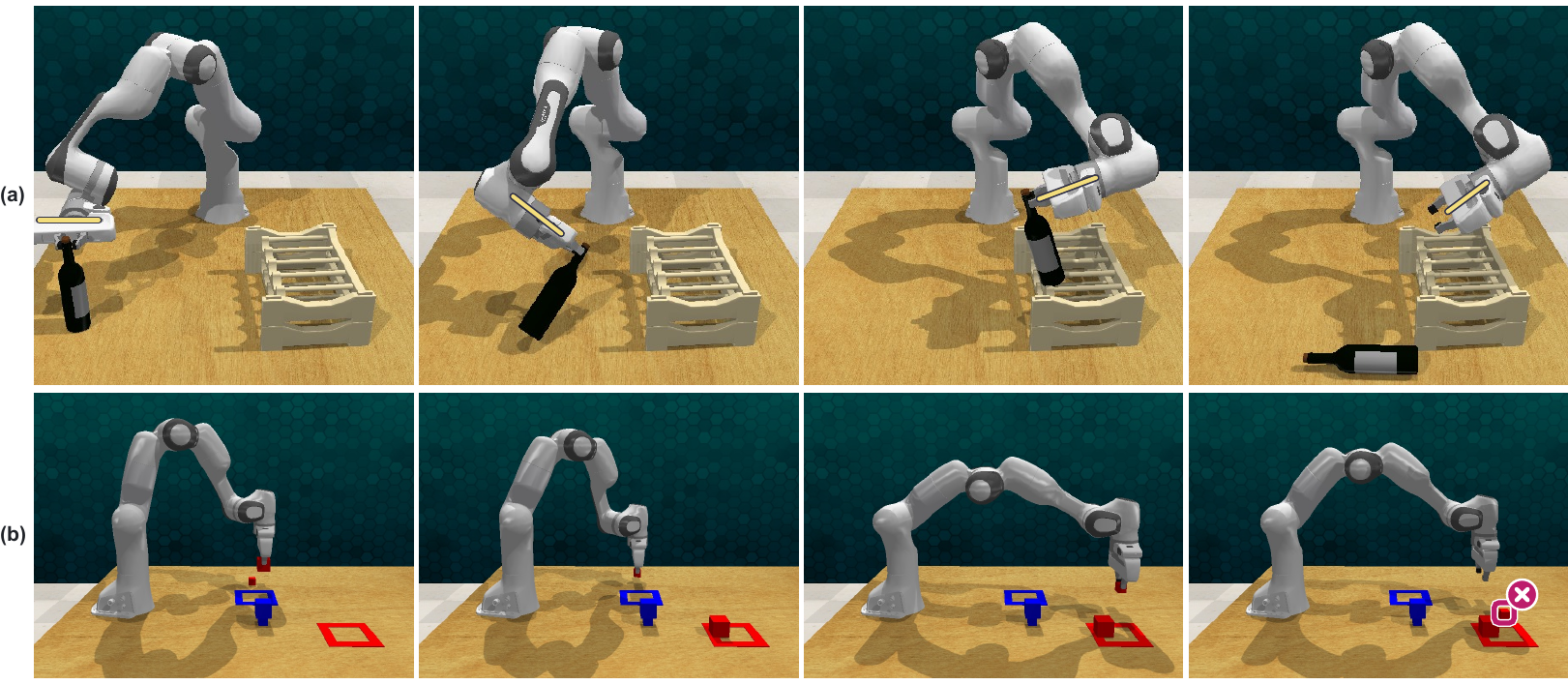}
    \caption{Examples of failure cases in RLBench rollouts, from left to right.
    (a) In \textit{Stack Wine}, yellow lines mark the gripper orientation during a large rotation of the arm. The bottle is still tilted at release and lands outside the rack.
    (b) In \textit{Hidden Block Assembly}, the side view shows the arm extending toward a target near its reach boundary, and the lower red block slides out of the matching region after release.}
    \label{fig:placement-errors}
\end{figure*}

\section{Training and Inference Setup}
\label{app:model-setup}

\subsection{Training Setup}
\label{app:training-setup}

Graph pretraining (Sec.~\ref{app:training-deployment}) uses a peak learning rate of $1\times10^{-4}$ for 8,000 steps on RLBench, 2,000 on VLABench, 20,000 on Franka, and 8,000 on AgileX. Joint policy training uses AdamW with $(\beta_1,\beta_2)=(0.9,0.95)$ and a cosine learning-rate schedule with a peak of $2.5\times10^{-5}$, with the global batch size and number of steps per platform in Table~\ref{tab:action-horizons}. We use bfloat16 precision and maintain an exponential moving average of the model parameters with decay 0.99. Each run uses four NVIDIA A100-SXM4 GPUs with 80\,GB of memory each.

Including $\lambda_1$ and $\lambda_2$ in Eq.~\eqref{eq:total-objective}, the loss weights are 0.1 for $\mathcal L_{\mathrm{sub}}$; 0.1 for alignment, 0.1 for existence, and 0.4 for reconstruction from each token set in $\mathcal L_{\mathrm{graph}}$; and 0.3 for CMG and 1.0 for actions in $\mathcal L_{\mathrm{gen}}$. The Huber threshold is $\delta=1$ in scaled coordinates. All terms are defined in Sec.~\ref{app:objective-components}, and the CMG and action terms are computed at the same sampled flow time.

\subsection{Model Architecture}
\label{app:model-architecture}

Table~\ref{tab:model-configuration} lists the architecture. OSGP adds \(N\) slot queries and linear heads to the shared VLM backbone rather than a separate network, and the Object-Wise Graph Encoder and geometric decoder are used only during training.

\subsection{Inference Setup}
\label{app:inference-setup}

Simulation rollouts run policy inference on an NVIDIA GeForce RTX 4090 GPU, and both real-world platforms use an off-board workstation with an NVIDIA GeForce RTX 5090 GPU. Table~\ref{tab:action-horizons} gives the action space and action horizon of each platform. At each policy call, the CMG and action streams are integrated jointly with ten Euler steps (Algorithm~\ref{alg:deployment-policy-call}), and only the dense action chunk is sent to the robot controller.

\section{Baseline Methods}
\label{app:baselines}

\noindent\textbf{Shared experimental settings.} We jointly train one policy per method in each of five groups: the two custom RLBench tasks, the three native RLBench tasks, the two VLABench tasks, the three Franka tasks, and the AgileX task. Within a group, all methods use the same demonstrations, camera views, robot state variables, control space, batch size, and number of training steps (Table~\ref{tab:action-horizons}). All methods also share the optimizer, learning-rate schedule, action horizon, and number of integration steps in Sec.~\ref{app:model-setup}. All methods except \(\pi_{0}\) initialize the policy from the same pretrained \(\pi_{0.5}\) checkpoint, so Textual Subtask, VLM+\(\pi_{0.5}\), Subgoal Image, and ACoT-VLA differ from Graph2Act-VLA in the intermediate representation they add to \(\pi_{0.5}\). VLM+\(\pi_{0.5}\) additionally fine-tunes a separate Qwen3-VL-4B-Instruct to predict its subtask text. Textual Subtask, VLM+\(\pi_{0.5}\), and \mbox{Subgoal Image} take the stage boundaries or subtask text they require from the same annotations as Graph2Act-VLA (Sec.~\ref{app:automatic-annotation}), but not the graph. Graph pretraining of Graph2Act-VLA (Sec.~\ref{app:training-deployment}) updates only the Object-Wise Graph Encoder, including its Learnable Slot Embeddings in Eq.~\eqref{eq:object-wise-graph-encoder}, and the geometric decoder, not the VLM backbone or the Action Expert. We evaluate the final checkpoint with the success criteria and trial counts in Sec.~\ref{app:task-protocols}.

\noindent\textbf{\boldmath$\pi_{0}$ and $\pi_{0.5}$.} We fine-tune all parameters of the official pretrained checkpoints on demonstrated action chunks. Both map images, robot state, and instruction directly to dense actions, and our \(\pi_{0.5}\) baseline is fine-tuned without the subtask-text objective.

\noindent\textbf{Textual Subtask.} This baseline is Graph2Act-VLA without OSGP and CMG (\textit{Subtask only} in Sec.~\ref{app:per-task-ablation}). The semantic branch predicts latent subtask states from the policy context under supervision from the current stage description, and the Action Expert reads the predicted states.

\noindent\textbf{\boldmath VLM+$\pi_{0.5}$.} We fine-tune a separate Qwen3-VL-4B-Instruct end to end to predict annotated subtask text from images, robot state, and instruction. Its predicted text conditions \(\pi_{0.5}\) during training and deployment.

\noindent\textbf{Subgoal Image.} Inspired by CoT-VLA, a prediction head regresses the SigLIP features of a single-view image at the annotated stage endpoint from the current images, robot state, and instruction, with a mean squared error loss. \(\pi_{0.5}\) reads the predicted features during training and deployment.

\noindent\textbf{ACoT-VLA.} We use the official implementation with both reasoners enabled and, as in the original method, build it on \(\pi_{0.5}\). The Explicit Action Reasoner (EAR) predicts a coarse trajectory, and the Implicit Action Reasoner (IAR) extracts action features from the vision--language backbone.

\balance
\section{Failure Case Analysis}
\label{app:failure-cases}

Figure~\ref{fig:placement-errors} shows two failure cases in RLBench rollouts. In both cases, the policy moves the object toward the correct target, the rack in (a) and the matching red region in (b), and the failure arises in the final placement.

\begin{enumerate}
\item \textbf{Large arm reconfiguration.}
In \textit{Stack Wine}, inserting the bottle requires turning it from lying to upright, which involves a large rotation of the whole arm. The bottle is still tilted when the gripper opens, so it falls outside the rack (Fig.~\ref{fig:placement-errors}(a)).

\item \textbf{Target near the reach limit.}
In \textit{Hidden Block Assembly}, the target region of the lower red block lies near the boundary of the arm's reachable workspace. The block enters the region but slides out after release (Fig.~\ref{fig:placement-errors}(b)).
\end{enumerate}

\end{document}